%% file: main.tex
\documentclass[10pt,twocolumn,letterpaper]{article}

\usepackage{paperstyle}
\usepackage{tikz} 
\usetikzlibrary{arrows.meta} 
\usepackage{amsmath}
\usepackage{booktabs}
\usepackage{multirow}
\usepackage[table]{xcolor}
\usepackage{makecell}
\usepackage{fix-cm}
\usepackage{placeins}
\usepackage{xcolor}
\usepackage{amssymb}
\usepackage{fontawesome5}
\usepackage{mathtools}
\usepackage{arydshln}
\definecolor{shotblue}{RGB}{224,235,250}
\definecolor{consgreen}{RGB}{224,240,225}
\definecolor{alignyellow}{RGB}{253,243,205}
\definecolor{qualpurple}{RGB}{238,231,247}
\definecolor{auxpink}{RGB}{250,225,226}

\definecolor{linkblue}{rgb}{0.21,0.49,0.74}
\usepackage[pagebackref,breaklinks,colorlinks,allcolors=linkblue]{hyperref}

\usepackage{pdfrender}
\newcommand{\titlekeep}[2]{\begingroup\sbox0{#1}\sbox2{#2}%
  \sbox2{\resizebox{\dimexpr\wd0-0.1pt\relax}{!}{\usebox2}}%
  \raisebox{0pt}[\ht0][\dp0]{\makebox[\wd0][c]{\usebox2}}\endgroup}
\newcommand{\titleink}[1]{{\fontfamily{augie}\selectfont\textpdfrender{TextRenderingMode=FillStroke,LineWidth=0.45pt}{#1}}}
\newcommand{\titlescript}[1]{{\fontfamily{pzc}\fontseries{m}\selectfont\textpdfrender{TextRenderingMode=FillStroke,LineWidth=0.3pt}{#1}}}
\title{\texorpdfstring{\titlekeep{Draw}{\titleink{Draw}} Once, \titlekeep{Tell the Story}{\titlescript{Tell the Story}\kern2pt}: Multi-Shot Video Generation from a Single Character Sketch}{Draw Once, Tell the Story: Multi-Shot Video Generation from a Single Character Sketch}}

\newcommand{\authorlink}[2]{\href{#1}{\textbf{#2}}}
\author{%
\raisebox{14pt}[0pt][0pt]{\begin{tabular}[t]{@{}c@{}}
\authorlink{https://thecoder1012.github.io/}{Arkaprabha Basu}$^{1,2}$, \quad
\authorlink{https://chaitron.github.io/}{Chaitat Utintu}$^{1,3}$, \quad
\authorlink{https://www.surrey.ac.uk/people/yi-zhe-song}{Yi-Zhe Song}$^{1}$
\\
$^{1}$SketchX, CVSSP, University of Surrey \quad $^{2}$CoSTAR National Lab \quad $^{3}$UKRI AI: CDT in AI
\\
\texttt{\{a.basu, chaitat.u, y.song\}@surrey.ac.uk} \quad $|$ \quad
\textbf{\href{https://thecoder1012.github.io/draw_once_storyboard/}{Project Page}} \quad $|$ \quad
\textbf{\href{https://github.com/Thecoder1012/draw_once_msstoryboard}{Code}}
\end{tabular}}%
\end{tabular}\vspace{0pt}\begin{tabular}{@{}c@{}}%
}

\definecolor{highlightyellow}{HTML}{FFFFCC}
\definecolor{highlightwhite}{HTML}{FFFFFF}
\definecolor{storyteal}{HTML}{000000}

\definecolor{videoblue}{HTML}{DAE8FC}

\definecolor{awiblue}{HTML}{3399FF}

\colorlet{blue}{black}
\newcommand{\nfix}[1]{#1}
\begin{document}
\twocolumn[{%
\renewcommand\twocolumn[1][]{#1}%
\maketitle
\centering
\vspace{-1.6em}
\includegraphics[width=\textwidth]{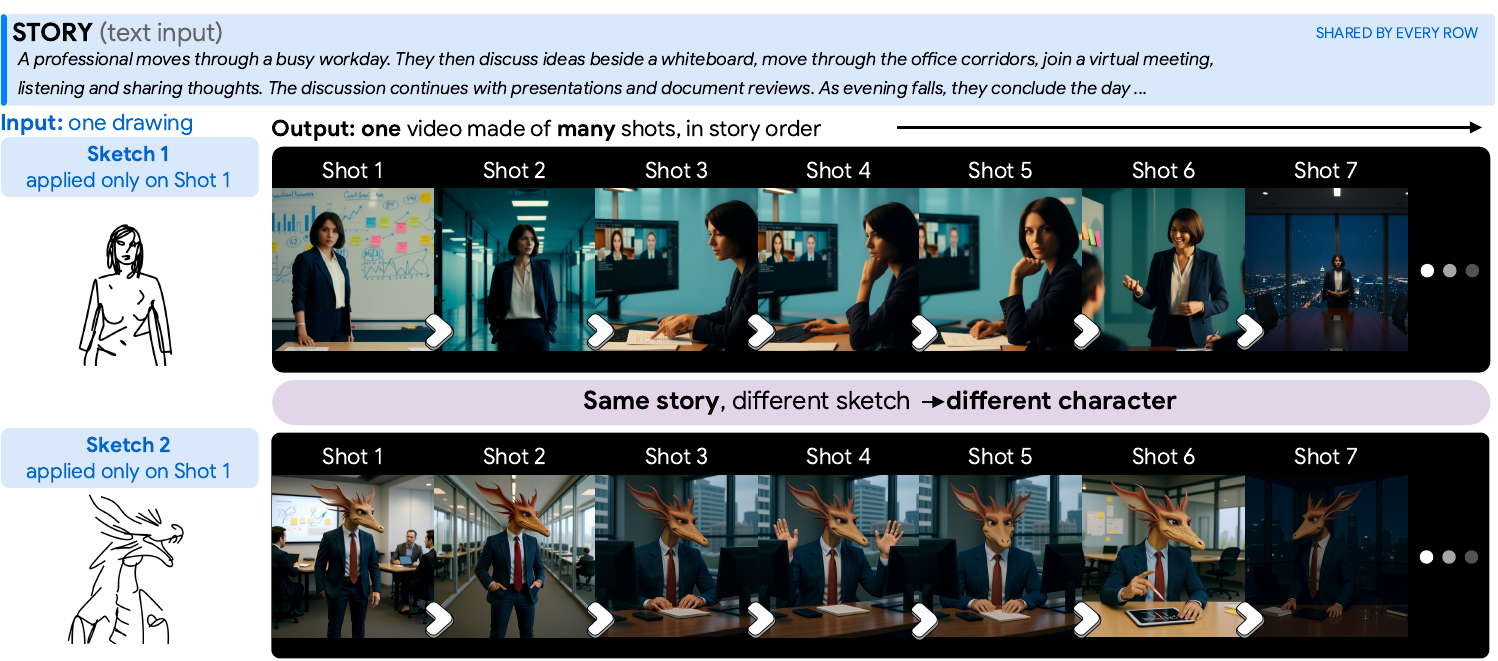}
\vspace{-2em}
\captionof{figure}{\textcolor{blue}{\textbf{Draw the character once; the story does the rest.} One narrative (top) and two different character sketches (left) yield two complete multi-shot videos. The drawing decides \emph{who} the character is, something no prompt could have told apart, while the narrative drives its actions, viewpoints, and scenes, and the character keeps its drawn identity throughout.}}
\label{fig:teaser}
\vspace{1em}
}]
\input{sec/0_abstract}    
\input{sec/1_intro}
\input{sec/related_works}
\input{sec/methodology}
\input{sec/experiments}

\input{sec/conclusion}
\input{sec/acknowledgements}

\input{sec/X_suppl}

\end{document}

%% file: sec/0_abstract.tex
\vspace*{-0.2em}
\begin{abstract}
\par\vspace{-1.3em}
A storyboard sketch does two jobs: it establishes \emph{who} a character is, and it specifies \emph{where and how} that character appears in one shot. Current sketch-guided multi-shot video generation asks for both from every shot: the same character is redrawn per shot, and every redraw can change its identity. Only the first job is irreplaceable: a character that does not yet exist cannot be photographed, and text cannot pin down a specific silhouette or costume. The second can be delegated to the narrative, with a sketch reintroduced only where text is the wrong tool. We therefore generate multi-shot video from a \emph{single} character sketch and a textual story. With no sketch re-pinning the character at every shot, identity must be carried by generation itself: \emph{Scored Canonical Anchoring} (SCA) re-anchors the drawn character at every scene cut, \emph{Chained Presence Injection} (CPI) keeps it present as text-driven keyframes progress an action within a shot, and \emph{Adaptive Waypoint Insertion} (AWI) gives difficult keyframe transitions extra temporal support. We further introduce \emph{ControlSketch-Story}, a single-sketch multi-shot benchmark. With one sketch instead of ten, our framework matches a per-shot-sketch baseline built on the same backbones, and improves temporal consistency ($+4\%$) and event completion ($+4\%$) given the same first frame as input.
\end{abstract}

%% file: sec/related_works.tex
\definecolor{shotbadgered}{HTML}{C62828}
\definecolor{kfbadgefill}{HTML}{EEEEEE}

\newcommand{\shotcircle}[1]{%
  \raisebox{0.1ex}{%
    \textcolor{shotbadgered}{%
      \scalebox{0.88}{%
        \textcircled{\textcolor{black}{\scriptsize\bfseries #1}}%
      }%
    }%
  }%
}

\newcommand{\kfbadge}[1]{%
  \begingroup
  \setlength{\fboxsep}{0.45pt}%
  \setlength{\fboxrule}{0.4pt}%
  \raisebox{0.05ex}{%
    \fcolorbox{black}{kfbadgefill}{%
      {\scriptsize\bfseries #1}%
    }%
  }%
  \endgroup
}
\vspace*{-0.5em}
\section{Related Work}
\label{sec:related}
\vspace{-6pt}
\begin{figure*}
    \centering
    \includegraphics[width=\textwidth]{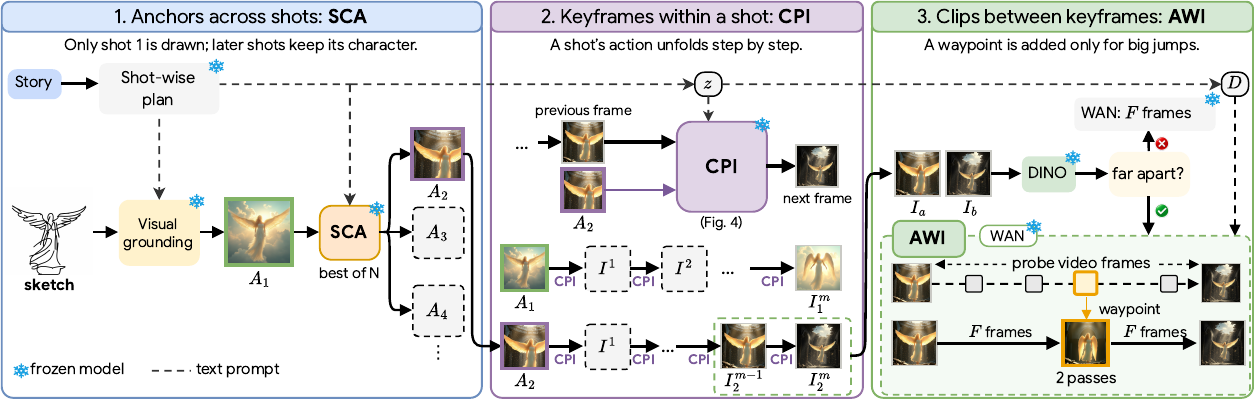}
\vspace{-20.1pt}%
    \caption{\capnew{\textbf{Method overview.} From left to right, our method takes up the three problems of \cref{fig:introduction}. \textbf{1.~SCA} keeps the character (\cref{fig:introduction}a). Only the first shot is ever drawn; from then on, each new anchor $A_k$ carries that drawing's character, never the previous shot's, keeping the truest of several tries. \textbf{2.~CPI} stops flaws from piling up (\cref{fig:introduction}b). As a shot unfolds, its anchor returns at every edit, quietly reminding each keyframe who the character really is (\cref{fig:cpi_method}). \textbf{3.~AWI} handles the big jumps (\cref{fig:introduction}c). Close keyframes simply share one video. When two lie far apart, however, that video becomes a trial run: its selected frame, the waypoint, splits the gap so neither half runs out of frames.}}
    \label{fig:methodology}
\end{figure*}

\noindent\textbf{Sketch-Guided Visual Generation.}
Text says \emph{what} should appear; sketches add pose, layout, and composition. Early sketch-to-image methods learned this correspondence from paired data~\cite{sketchygan,sketchycoco,deepfacedrawing,picturethatsketch}, and diffusion broadened it through partial noising~\cite{meng2022sdedit}, injected spatial features~\cite{zhang2023controlnet,mou2024t2iadapter,zhao2023unicontrolnet}, regional or reference guidance~\cite{li2023gligen,ye2023ipadapter}, and better alignment or lower training cost~\cite{li2024controlnetplusplus,mo2024freecontrol,lin2024ctrlx,tan2025ominicontrol}. For video, the guidance must also hold across frames: methods use spatial~\cite{videocomposer,controlavideo,controlvideo}, sparse~\cite{sparsectrl}, or motion guidance~\cite{dragnuwa,motionctrl,animatediff}, while sketch systems animate single drawings, sparse sketches, or line art~\cite{flipsketch,sketchvideo,vidsketch,tooncomposer,sketchkeyanime,lvcd,longanimation,sketchbetween,animeinterp}. All of these steer one visual state; carrying a subject through many must keep it without dragging along stale pose, scene or artifacts.\\
\noindent\textbf{Multi-Shot Storyboard Video Generation.}
Story visualization moved from image sequences~\cite{li2019storygan,cpcsv,storydalle,makeastory,storygptv} to narrative planning, visual context~\cite{autostory,dreamstory,chosenone,consistory,storydiffusion}, and video diffusion now animates such content~\cite{vdm,makeavideo,imagenvideo,phenaki,videoldm,videocrafter,lavie,svd,dynamicrafter,videocrafter2,cogvideox,hunyuanvideo,ltxvideo,wan2025wan}. \nadd{Long-form} methods propagate temporal context~\cite{genlvideo,freenoise,streamingt2v,fifodiffusion,freelong,ouroboros}. However, multi-shot methods organize generation through planning, keyframes, attention, or memory~\cite{videostoryboarding,vgot,moviedreamer,animeshooter,shotadapter,stage,holocine,filmweaver,storymem,entitymem,onestory,groundshot}. Closest to our method are user-supplied \emph{reference image} through a story, shot by shot~\cite{jiang2025vace,liu2025phantom,hunyuanvideo} or at storyboard level~\cite{huang2026dreamshot}. The only prior attempt at multi-shot sketch guidance~\citep{xu2026drawvideo} supplies a sketch per shot. Rather, we ground the character once and let story intent guide later shots freely preserving that character.\\
\noindent\textbf{Cross-Shot Consistency \& Temporal Inbetweening.}
Without multiple sketches, character identity must persist through pose and scene changes. Subject-specific tuning~\cite{textualinversion,dreambooth,customdiffusion}, tuning-free reference encoders~\cite{ye2023ipadapter,photomaker,instantid,pulid}, and shared features, motion, attention or memory~\cite{animateanyone,magicanimate,unianimate,idanimator,consisid} all help here. Identity alone, however, does not make successive states connect naturally. Classical interpolation estimates intermediate frames~\cite{superslomo,dain,rife,film,amt}, while diffusion-based inbetweening and first--last-frame (FLF) synthesis generate motion between specified endpoints~\cite{seine,generativeinbetweening,madiff,fcvg,framer,posefuse,anchoringrescaling,tooncomposer}. Yet under a fixed frame budget, a large gap is rarely crossed in full; \nadd{we therefore add temporal support where the jump demands it.}

%% file: sec/methodology.tex
\vspace{-1em}
\section{Methodology}
\vspace{-0.5em}
\textbf{Overview.}
Drawing a character once is easy; carrying it through a whole story is not. In our pipeline (\cref{fig:methodology}), the sketch decides \emph{who} the character is and the story everything else; SCA, CPI and AWI (\cref{sec:sca,sec:cpi,sec:awi}) answer the three problems of \cref{fig:introduction} in turn.  \\
\textbf{Notation.}
\label{sec:problem}
\noindent Given a single sketch $S$ and story intent $G$, we seek a $K$-shot narrative whose subject persists as actions, viewpoints, and scenes change. We decompose $G$ into shot-wise appearance/story prompts $\{(a_k,s_k)\}_{k=1}^{K}$, editing/transition prompts $\{z_k^i\}$, $\{D_k^i\}$, transfer prompts $p_k=(p_k^s,p_k^p,p_k^j)$, and boundary labels $\{b_k\}_{k=2}^{K}$. Because $S$ is provided once, it grounds $A_1$; later anchors follow $b_k$. Setting $I_k^0=A_k$, each shot expands into derivative keyframes $\{I_k^i\}_{i=1}^{m}$, while adjacent states $(I_k^{i-1},I_k^i)$ must be connected under a fixed budget despite unequal endpoint changes. 

\vspace{-0.3em}
\subsection{Scored Canonical Anchoring (SCA)}
\label{sec:sca}
\vspace{-0.3em}
\nadd{In the single-sketch setting, later} shots must keep the character of the first sketch, but not its scene. So SCA grounds the character once, separates it from its background, and reuses this canonical identity at every new scene.
\vspace{-12pt}
\paragraph{Canonical Anchoring.}
The sketch $S$ is consumed once and colourised under Canny guidance and the first-shot appearance $a_1$ to obtain the initial anchor $A_1$. From its foreground mask $M$, we construct a canonical character $\chi$ and the first-shot background $\beta_1$ on a neutral canvas $\gamma$,
\vspace{-5.5pt}
\begin{equation}
\chi = M\odot A_1 + (1-M)\gamma,
\quad
\beta_1 = (1-M)\odot A_1 + M\gamma .
\label{eq:canonical_pair}
\vspace{-0.8em}
\end{equation}
For $b_k=\mathrm{scene\mbox{-}cut}$, anchor generation returns to $\chi$, preventing the propagation of drift accumulated in previous shots. We factorise shot $k$'s transfer through editor $\mathcal{E}$ into
scene and pose changes,
\vspace{-0.5em}
\begin{align}
\widetilde{A}_k^s=\mathcal{E}(\chi,p_k^s), \qquad
\widetilde{A}_k^{sp}=\mathcal{E}(\widetilde{A}_k^s,p_k^p)\nfix{,}
\label{eq:sca_factorised}
\end{align}
\par\vspace{-0.5em}
\noindent where $p_k^{\,s}$ moves the character into the target scene and $p_k^{\,p}$ into the pose that shot needs. On failure, we evaluate a joint transfer $\tilde A_k^{\,j}=\mathcal{E}(\chi,p_k^{\,j})$. Since reference-conditioned editing is stochastic, we sample $N$ candidates at each stage and select using the rule below.
\vspace{-12pt}
\paragraph{Scored Selection.}
For a candidate $C$ with foreground mask $M_c$, SCA evaluates
three complementary axes,
\vspace{-0.5em}
{\small
\begin{alignat}{1}
\iota(C)
&=
\left\langle
f(M_c\odot C+(1-M_c)\gamma),f(\chi)
\right\rangle
\,\textcolor{blue!70!black}{\blacktriangleright}\,
\text{\scriptsize identity},
\nonumber\\
\nu(C)
&=
1-
\left\langle
f((1-M_c)\odot C+M_c\gamma),f(\beta_1)
\right\rangle
\,\textcolor{blue!70!black}{\blacktriangleright}\,
\text{\scriptsize scene departure},
\nonumber\\
\xi(C)
&=
\psi(c_k,C)
\,\textcolor{blue!70!black}{\blacktriangleright}\,
\text{\scriptsize target scene}\nfix{,}
\label{eq:sca_scores}
\end{alignat}
}
\par\vspace{-0.5em}
\noindent where $f$ is the normalised DINOv2~\citep{oquab2023dinov2} embedding, $\psi$ is CLIP~\citep{radford2021learningclip} similarity, and $c_k$ is the target-scene description derived from $a_k$.
A candidate is valid if it preserves identity,
$\iota(C)\geq\tau_{\iota}$, and improves target-scene alignment over
the original anchor, $\xi(C)>\psi(c_k,A_1)$. \nfix{Scene} departure
$\nu(C)$ is used for ranking rather than as a hard validity criterion.
Valid candidates are ranked by the sum of the three scores.
The same rule is applied at each transfer stage,
and the highest-ranked candidate is retained. Further details are provided in the supplementary.

\vspace{-0.5em}
\subsection{Chained Presence Injection (CPI)}
\label{sec:cpi}
\begin{figure}[!htb]
\vspace{-0.5pt}%
    \centering
        \includegraphics[width=\linewidth]{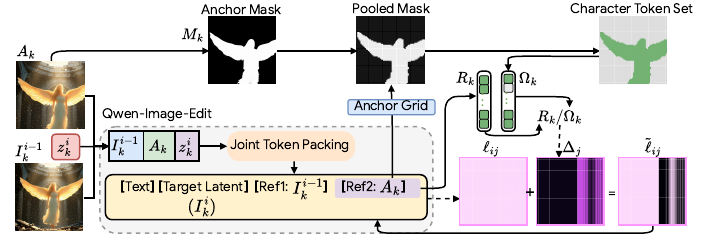}
\vspace{-22.0pt}%
    \caption{\capnew{\textbf{Chained Presence Injection.} The previous keyframe $I_k^{i-1}$ knows the action; the anchor $A_k$, grounded from the sketch, knows the character, but also its old scene. So the pooled mask keeps only the character $\Omega_k$, and an offset $\Delta_j$ mutes the rest.}}
    \label{fig:cpi_method}
\end{figure}

\begin{figure}[!ht]
\vspace{-3.1pt}%
    \centering
    \includegraphics[width=\linewidth]{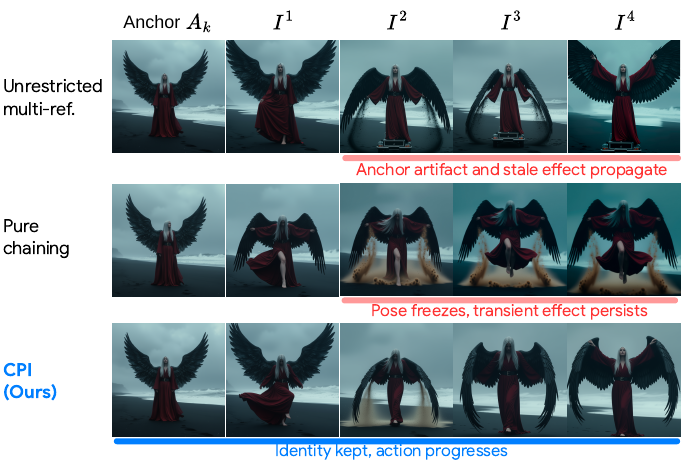}
\vspace{-20.5pt}%
    \caption{\capnew{\textbf{Why CPI.} One shot is expanded from the same anchor $A_k$ (left) in three ways. Unrestricted multi-reference (top) lets the editor see all of the anchor, so its artifact and stale effect leak into the later keyframes. Pure chaining (middle) keeps only the previous keyframe. Each frame leans on the one before, so the pose freezes and a transient effect persists throughout. Instead, CPI (bottom) corrects the anchor attention so that only the anchor character can get through. The identity comes from the anchor, the motion from the previous keyframe, and the action keeps moving.}}
    \label{fig:cpi}
\end{figure}

\vspace{-0.4em}
Within a shot, $A_k$ must expand into derivative keyframes while preserving identity and allowing the intended action ($\{z_k^i\}$) to unfold. Editing every keyframe from $A_k$ resets the action, while chaining lets it progress but lets appearance drift (\cref{fig:cpi}). 
We therefore introduce \emph{Chained Presence Injection} (CPI\nadd{, \cref{fig:cpi_method}}), which keeps the evolving keyframe as the primary reference while selectively restricting the shot anchor to character context.

\vspace{-0.1em}
For simplicity, within shot $k$, we omit the shot index and write $I^0=I_k^0=A_k$, $I^i=I_k^i$, and $z^i=z_k^i$. Pure chaining uses $I^i=\mathcal{E}(I^{i-1},z^i)$, so $I^{i-1}$ carries the preceding action and each edit needs to realise only the next change. However, transient states are inherited by subsequent hops (\cref{fig:cpi}, \emph{middle}). Supplying $A_k$ as an additional reference counters this drift, yielding $I^i=\mathcal{E}\!\left(I^{i-1},A_k,z^i\right)$, but also exposes artifacts and stale scene content from $A_k$ (\cref{fig:cpi}, \emph{top}). 

\vspace{-1em}
\paragraph{Presence Injection.}
CPI restricts the auxiliary anchor at the attention level rather than exposing all anchor content. Let $M_k$ denote the foreground mask of $A_k$ and $R_k$ its contiguous token span in the joint attention sequence. Projecting $M_k$ onto the anchor-token grid gives,
\vspace{-0.5em}
{\small
\begin{equation}
\Omega_k=
\left\{
j\in R_k:
(\mathcal{P}M_k)_j\geq\tau_{\mathrm{mask}}
\right\},
\label{eq:cpi_omega}
\end{equation}
}
\par\vspace{-0.5em}
\noindent where $\mathcal{P}$ denotes spatial max pooling and $\tau_{\mathrm{mask}}$ the foreground-token threshold. CPI enforces this character/background partition during derivative editing directly in scaled dot-product attention~\cite{vaswani2017attention}, whose pre-softmax logit is $\ell_{ij}=\langle\mathbf{q}_i,\mathbf{k}_j\rangle/\sqrt{d_h}$. For the auxiliary anchor columns, it introduces the query-independent offset
\vspace{-0.5em}
{\small
\begin{equation}
\Delta_j=
\begin{cases}
-\Lambda, & j\in\nfix{R_k/\Omega_k},\\[2pt]
0, & \text{otherwise}\nfix{,}
\end{cases}
\label{eq:cpi_mask}
\end{equation}
}
\par\vspace{-0.2em}
\noindent which modifies attention as $\widetilde{\ell}_{ij}=\ell_{ij}+\Delta_j$.
A large $\Lambda$ therefore suppresses direct attention to anchor-background tokens, while anchor-character tokens retain their natural attention weights without positive bias. We apply it throughout double-stream attention during each derivative edit. 

\vspace{-0.65em}
\subsection{Adaptive Waypoint Insertion (AWI)}
\label{sec:awi}
\vspace{-0.4em}
Adjacent keyframes can differ by very different amounts of motion, yet every pair receives the same temporal budget $F$. AWI therefore allocates additional support only to difficult transitions, selecting a waypoint from the video model's own trajectory rather than synthesising one independently.

\noindent\textbf{Triggering and Probing.}
For adjacent keyframes $I_a=I_k^{i-1}$ and $I_b=I_k^i$, we measure their
endpoint separation using normalised DINOv2~\citep{oquab2023dinov2} embeddings,
$\rho_{ab}=1-\langle f(I_a),f(I_b)\rangle$.
AWI is triggered when $\rho_{ab}>\rho_{\mathrm{th}}$.
If AWI is not triggered, we retain the direct FLF result.
Otherwise, the same FLF rollout serves as a probe, exposing how the video
model naturally traverses the endpoint pair and providing candidate frames
for waypoint selection.
The probe need not progress uniformly or follow a straight route between its
endpoints. Motion may accelerate, slow, or deviate from the direct path.
To describe each probe frame, AWI uses the feature-space direction
$u=f(I_b)-f(I_a)$. 
For probe frame $\mathsf{J}_t$, we decompose
$f(\mathsf{J}_t)-f(I_a)$ into endpoint-directed
progress along the chord and off-chord residual,
\vspace{-0.8em}
{\small
\begin{align}
\pi(t)
&=
\frac{\left\langle f(\nfix{\mathsf{J}_t})-f(I_a),u\right\rangle}{\|u\|_2^2},
\label{eq:awi_progress}\\[-1pt]
\delta(t)
&=
\left\|f(\nfix{\mathsf{J}_t})-f(I_a)-\pi(t)u\right\|_2 .
\label{eq:awi_deviation}
\end{align}
}
\par\vspace{-0.5em}
\noindent Thus, $\pi(t)$ measures progress toward $I_b$, while $\delta(t)$ captures
off-chord motion omitted by the projection.
\vspace{-1.2em}
\vspace{-0.3em}
\paragraph{Geometric Mode.}
A probe may realise endpoint change earlier or later than the temporal midpoint. For probes with limited off-chord structure, Geometric mode ignores time and asks which probe frame reaches half the endpoint-directed progress. Using the projected progress $\pi(t)$, AWI selects
\vspace{-0.6em}
{\small
\begin{equation}
t_{\mathrm{geom}}
=
\arg\min_{t\in\mathcal{H}}
\left|
\pi(t)-\frac{1}{2}
\right|.
\label{eq:awi_geom}
\end{equation}
}
\par\vspace{-0.6em}
\noindent If no probe frame reaches $\pi(t)=\tfrac{1}{2}$, the closest realised state is used from a set of admissible frames, $\mathcal{H}$. Further details are provided in the supplementary.
\vspace{-1.2em}
\paragraph{Balanced Mode.}
Realised probe states can retain substantial off-chord displacement. In such cases, a frame near half projected progress
may still remain difficult to connect to one or both endpoints. Balanced mode
therefore ignores geometric halfwayness and selects, among $\mathcal{H}$, the
realised state that minimises the harder endpoint burden:
\vspace{-0.6em}
{\small
\begin{equation}
t_{\mathrm{bal}}
=
\arg\min_{t\in\mathcal{H}}
\max_{x\in\{a,b\}}
\sum_{r\in\mathcal{M}}w_r\bar d_x^r(t).
\label{eq:awi_bal}
\end{equation}
}
\par\vspace{-0.6em}
\noindent Here, $\mathcal{M}=\{\mathrm{DINO},\mathrm{CLIP}\}$ and $\bar d_x^r(t)$ is
the normalised distance to endpoint $x$. 
This bottleneck view is illustrated in~\cref{fig:quant_awi}a, where waypoint insertion
reduces the two resulting sub-gap burdens. 
Probe-specific weighting and normalisation are detailed in the
supplementary.
\vspace{-1.2em}
\paragraph{Waypoint Mode Gate.}
AWI selects between the two objectives from the geometry of the realised probe.
We stack its mean-centred DINOv2~\citep{oquab2023dinov2} frame embeddings into a matrix and compute its
two leading singular values $\sigma_1 \geq \sigma_2$; the full SVD construction
is given in the supplementary. Their ratio
$\kappa=\sigma_2/\sigma_1$ measures secondary variation relative to the
dominant feature-space direction. Small $\kappa$ indicates an approximately
one-dimensional trajectory, for which projected progress is sufficient;
larger $\kappa$ indicates stronger secondary variation, favouring Balanced
mode. Using a fixed threshold $\kappa_{\mathrm{th}}$, we select
\vspace{-0.8em}
{\small
\begin{equation}
t^\star=
t_{\mathrm{geom}}\;\text{if }\kappa\leq\kappa_{\mathrm{th}},
\quad
t_{\mathrm{bal}}\;\text{otherwise}.
\label{eq:awi_gate}
\vspace{-0.5em}
\end{equation}
}
The resulting frame $I_\star=\nfix{\mathsf{J}_{t^\star}}$ splits $(I_a,I_b)$ into
$(I_a,I_\star)$ and $(I_\star,I_b)$, each receiving the full $F$-frame budget.
Further details are provided in the supplementary.

%% file: sec/experiments.tex
\vspace{-0.5em}
\section{Experimental Analysis}
\vspace{-0.6em}
\noindent\textbf{ControlSketch-Story Dataset.}
\label{sec:controlsketch_story}
To evaluate single-sketch story generation, we introduce
\textbf{ControlSketch-Story}, constructed from
ControlSketch~\citep{du2026teaching,arar2025swiftsketch}. Each of the 207 sketches is expanded
into a ten-shot narrative with shot-wise appearance and story annotations~\citep{xu2026drawvideo},
yielding 2,070 shots across 40 character classes while retaining one
visual condition per story. \nfix{The 40 classes span three tiers: humanoids (8 classes, 79 stories), expressive animals (17, 84), and other creatures (15, 44).} \nfix{The narratives and annotations were generated with Claude Opus 4.8, and the authors interactively edited, repeatedly checked, and then approved every story.} Construction details are in the supplementary.\\
\noindent\textbf{Evaluation Benchmarks.}
\nadd{We compare on two benchmarks. ControlSketch-Story covers the single-sketch setting, and} for the prior per-shot setting we also report on the three small subsets released with~\citep{xu2026drawvideo}, which supply a sketch for every shot.\\
\noindent\textbf{Baselines.}
\nadd{We group the baselines by input. 
Our budget study (\cref{tab:sketch_budget}) and DrawVideo~\citep{xu2026drawvideo} use per-shot sketches, repeated on ControlSketch-Story.
Our grounded $A_1$ goes to subject-to-video models (VACE~\citep{jiang2025vace}, Phantom~\citep{liu2025phantom}, HunyuanCustom~\citep{hunyuanvideo}) with the same per-shot prompts; StoryDiffusion keyframes, given a character reference, are animated by Wan2.2 I2V; and SketchVideo, VidSketch and FlipSketch see one shot at a time.}\\
\noindent\textbf{Implementation Details.} 
\nadd{We use Qwen2.5-7B~\citep{qwen2.5-VL} to split the story into shots. Later, FLUX.1-dev~\citep{flux2024} with Canny conditioning grounds the sketch, while distilled Qwen-Image-Edit~\citep{wu2025qwenimagetechnicalreport} draws the anchors and keyframes, and a Wan2.2 distilled LoRA~\citep{wan2025wan} animates each pair of keyframes. Default hyperparameters are highlighted in \cref{tab:hyperparameter_sensitivity}.} \nadd{Further details are in the supplementary.}

\definecolor{skylocal}{HTML}{D6ECFA}

\definecolor{skylocal}{HTML}{D6ECFA}

\begin{table}[!h]
\centering
\caption{\nadd{\textbf{Quantitative comparison on the DrawVideo subsets (top) and ControlSketch-Story (bottom).}} LP: LPIPS; CL: CLIP; E: edge F1; TC/TL: temporal CLIP/LPIPS; St/S: static/story alignment; Ev: event completion; DC: dynamic control; P/S+P: prompt/sketch+prompt. Best in \textbf{bold}, second best \underline{underlined}.}
\vspace{-7.5pt}%

\label{tab:main_comparison}

\fontsize{5.15pt}{5.50pt}\selectfont
\setlength{\tabcolsep}{1.10pt}
\renewcommand{\arraystretch}{0.95}

\resizebox{\columnwidth}{!}{%
\begin{tabular}{l
ccc!{\vrule width 0.25pt}
cc!{\vrule width 0.25pt}
cc!{\vrule width 0.25pt}
cc}

\toprule

\multirow{2}{*}{\textbf{Method}}
& \multicolumn{3}{c!{\vrule width 0.25pt}}
  {\textbf{Shot Control}}
& \multicolumn{2}{c!{\vrule width 0.25pt}}
  {\textbf{Consistency}}
& \multicolumn{2}{c!{\vrule width 0.25pt}}
  {\textbf{Story}}
& \multicolumn{2}{c}
  {\textbf{Local Video}}
\\[-1pt]

\cmidrule(lr){2-4}
\cmidrule(lr){5-6}
\cmidrule(lr){7-8}
\cmidrule(lr){9-10}

&
LP$\downarrow$
&
CL$\uparrow$
&
E$\uparrow$
&
TC$\uparrow$
&
TL$\downarrow$
&
St$\uparrow$
&
S$\uparrow$
&
Ev$\uparrow$
&
DC$\uparrow$
\\

\midrule

\multicolumn{10}{l}{
\textcolor{blue}{\textbf{DrawVideo (AI-Gen, AnimeS, Self-C)}}
}\\

\multicolumn{10}{l}{
\textit{Single-shot sketch-to-video}
}\\

FlipSketch~\citep{flipsketch}
& 0.56 & 0.71 & 0.13
& 0.75 & 0.72
& 0.22 & 0.28
& 0.67 & 0.65
\\

VidSketch~\citep{vidsketch}
& 0.67 & 0.71 & 0.28
& 0.74 & 0.53
& 0.37 & 0.26
& 0.70 & 0.66
\\

SketchVideo-1~\citep{sketchvideo}
& 0.69 & 0.76 & 0.33
& 0.84 & 0.57
& 0.33 & 0.29
& 0.44 & 0.56
\\

SketchVideo-2~\citep{sketchvideo}
& 0.72 & 0.74 & 0.26
& 0.89 & 0.46
& 0.29 & 0.28
& 0.58 & 0.61
\\[1pt]

\multicolumn{10}{l}{
\textit{Text or reference, no sketch}
}\\

Wan2.2~\citep{wan2025wan} (P)
& --
& --
& --
& 0.88
& 0.37
& 0.26
& 0.24
& 0.33
& 0.51
\\

Wan2.2~\citep{wan2025wan} (S+P)
& 0.49
& \underline{0.78}
& 0.35
& 0.88
& 0.49
& 0.35
& 0.30
& 0.67
& 0.65
\\

StoryDiff.~\citep{storydiffusion}
& --
& --
& --
& 0.83
& 0.55
& 0.29
& 0.28
& 0.67
& 0.65
\\[1pt]

\multicolumn{10}{l}{
\textit{Reference-conditioned video model, given our $A_1$}
}\\

\textcolor{blue}{VACE~\citep{jiang2025vace}}
& \textcolor{blue}{0.76}
& \textcolor{blue}{0.70}
& \textcolor{blue}{0.25}
& \textcolor{blue}{0.91}
& \textcolor{blue}{\underline{0.32}}
& \textcolor{blue}{\underline{0.38}}
& \textcolor{blue}{0.28}
& \textcolor{blue}{0.73}
& \textcolor{blue}{\underline{0.72}}
\\

\textcolor{blue}{Phantom~\citep{liu2025phantom}}
& \textcolor{blue}{0.75}
& \textcolor{blue}{0.73}
& \textcolor{blue}{0.32}
& \textcolor{blue}{0.91}
& \textcolor{blue}{0.40}
& \textcolor{blue}{0.34}
& \textcolor{blue}{0.27}
& \textcolor{blue}{0.67}
& \textcolor{blue}{0.67}
\\

\textcolor{blue}{HunyuanCustom~\citep{hunyuanvideo}}
& \textcolor{blue}{0.79}
& \textcolor{blue}{0.70}
& \textcolor{blue}{0.24}
& \textcolor{blue}{0.80}
& \textcolor{blue}{0.52}
& \textcolor{blue}{0.28}
& \textcolor{blue}{0.27}
& \textcolor{blue}{0.57}
& \textcolor{blue}{0.61}
\\

\multicolumn{10}{l}{
\textit{Per-shot sketch}
}\\

DrawVid.~\citep{xu2026drawvideo}
& \underline{0.48}
& \underline{0.78}
& \underline{0.47}
& \underline{0.92}
& 0.38
& \underline{0.38}
& \underline{0.31}
& \underline{0.78}
& 0.70
\\[1pt]

\rowcolor{skylocal}
\textbf{Ours, one sketch}
& \textbf{0.29}
& \textbf{0.88}
& \textbf{0.73}
& \textbf{0.95}
& \textbf{0.21}
& \textbf{0.39}
& \textbf{0.33}
& \textbf{0.81}
& \textbf{0.78}
\\

\midrule

\multicolumn{10}{l}{
\textcolor{blue}{\textbf{ControlSketch-Story}}
}\\

\multicolumn{10}{l}{
\textcolor{blue}{\textit{Reference-conditioned video model, given our $A_1$}}
}\\

\textcolor{blue}{VACE~\citep{jiang2025vace}}
& \textcolor{blue}{0.72}
& \textcolor{blue}{0.75}
& \textcolor{blue}{0.20}
& \textcolor{blue}{0.91}
& \textcolor{blue}{0.29}
& \textcolor{blue}{\underline{0.34}}
& \textcolor{blue}{0.26}
& \textcolor{blue}{\underline{0.72}}
& \textcolor{blue}{\underline{0.70}}
\\

\textcolor{blue}{Phantom~\citep{liu2025phantom}}
& \textcolor{blue}{0.72}
& \textcolor{blue}{\underline{0.77}}
& \textcolor{blue}{0.19}
& \textcolor{blue}{0.87}
& \textcolor{blue}{0.34}
& \textcolor{blue}{0.33}
& \textcolor{blue}{\textbf{0.29}}
& \textcolor{blue}{0.62}
& \textcolor{blue}{0.65}
\\

\textcolor{blue}{HunyuanCustom~\citep{hunyuanvideo}}
& \textcolor{blue}{0.76}
& \textcolor{blue}{0.71}
& \textcolor{blue}{0.19}
& \textcolor{blue}{0.86}
& \textcolor{blue}{0.43}
& \textcolor{blue}{0.30}
& \textcolor{blue}{\underline{0.28}}
& \textcolor{blue}{0.61}
& \textcolor{blue}{0.63}
\\

\multicolumn{10}{l}{
\textcolor{blue}{\textit{Per-shot sketch}}
}\\

\textcolor{blue}{DrawVid.~\citep{xu2026drawvideo}}
& \textcolor{blue}{\underline{0.65}}
& \textcolor{blue}{\textbf{0.78}}
& \textcolor{blue}{\underline{0.45}}
& \textcolor{blue}{\underline{0.92}}
& \textcolor{blue}{\underline{0.28}}
& \textcolor{blue}{\textbf{0.36}}
& \textcolor{blue}{0.27}
& \textcolor{blue}{\underline{0.72}}
& \textcolor{blue}{0.69}
\\[1pt]

\rowcolor{skylocal}
\textcolor{blue}{\textbf{Ours, one sketch}}
& \textcolor{blue}{\textbf{0.64}}
& \textcolor{blue}{\textbf{0.78}}
& \textcolor{blue}{\textbf{0.46}}
& \textcolor{blue}{\textbf{0.95}}
& \textcolor{blue}{\textbf{0.26}}
& \textcolor{blue}{\underline{0.34}}
& \textcolor{blue}{\textbf{0.29}}
& \textcolor{blue}{\textbf{0.75}}
& \textcolor{blue}{\textbf{0.71}}
\\

\bottomrule
\end{tabular}%
}

\end{table}

\begin{figure}[!htb]
\includegraphics[width=\linewidth]{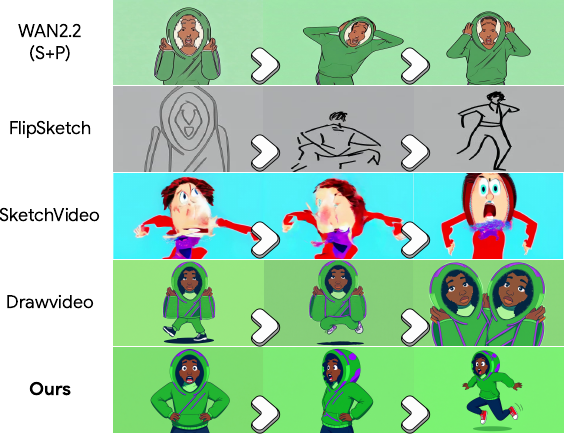}
\vspace{-21.4pt}%
\caption{\capnew{\textbf{Single-shot comparison.} One sketch, one prompt, five methods. FlipSketch never leaves the line drawing, SketchVideo distorts the face, and DrawVideo ends with two characters; ours, however, keeps the hooded character to the final jump.}}
\label{fig:singleshot}
\end{figure}
\begin{figure*}[!htb]
\vspace{-0.6pt}%
\includegraphics[width=\textwidth]{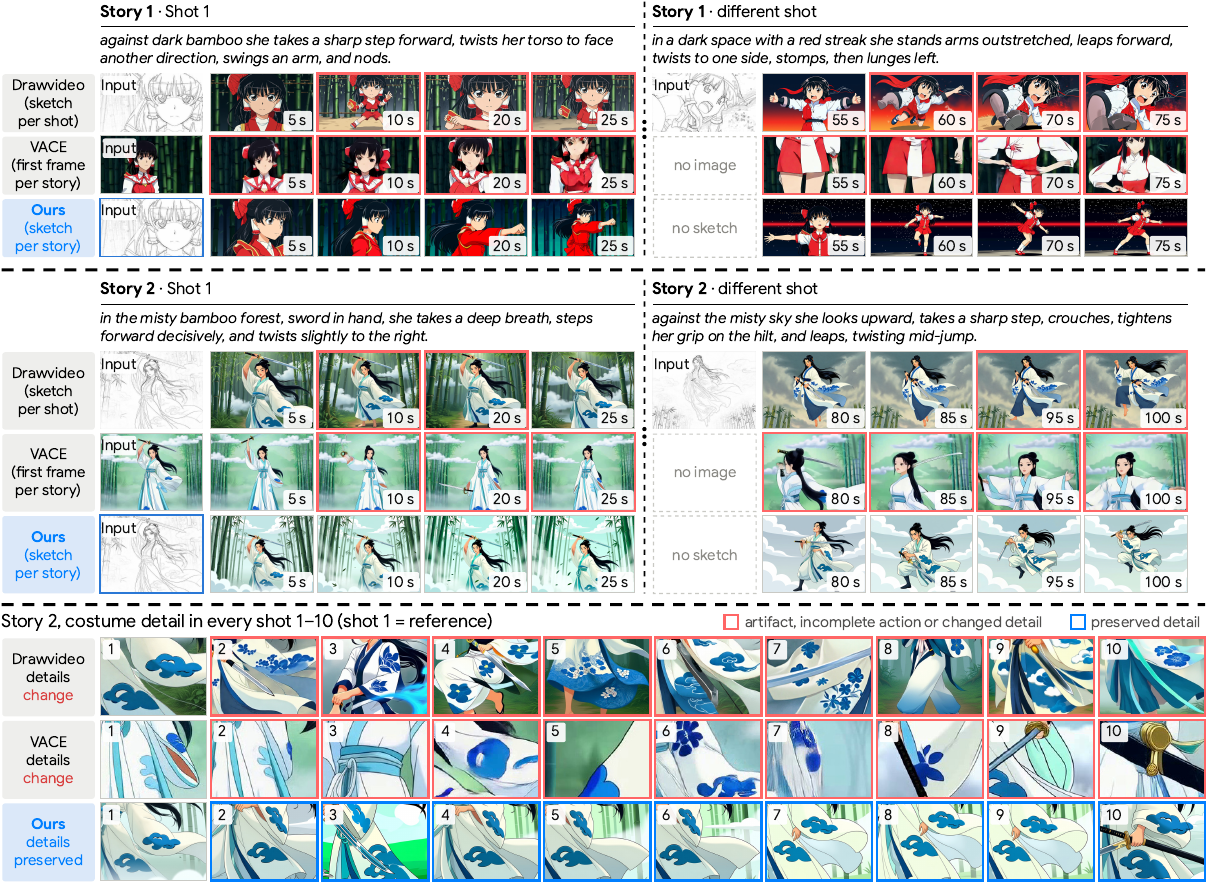}
\vspace{-20.6pt}%
\caption{\capnew{\textbf{Multi-shot comparison.} We show two stories with their first and a later shot. DrawVideo~\citep{xu2026drawvideo} receives a new sketch for each shot, and VACE grounds from the first frame. We, however, get the least help: one sketch, for the first shot only. Red denotes imperfect frames. In story~1, DrawVideo's girl flip ends in artifact-heavy frames, while VACE's face distorts and its later shot focuses on different areas. In story~2, DrawVideo's and VACE's swords stay inconsistent and distort later on. Ours plays every action out as written and preserves most of the objects and motion. Below, the robe's blue clouds follow story~2 through all ten shots: DrawVideo redraws them as flowers, VACE lets them come and go, and ours keeps them from first shot to last.}}
\label{fig:qual1}
\end{figure*}

\begin{table}[!htb]
\color{blue}
\centering
\caption{\textbf{Sketch-budget study on different metrics.} Same method, one to ten sketches. Best in \textbf{bold}, second \underline{underlined}.}
\vspace{-7.5pt}%

\label{tab:sketch_budget}

\scriptsize
\setlength{\tabcolsep}{3.0pt}
\renewcommand{\arraystretch}{1.05}

\resizebox{\columnwidth}{!}{%
\begin{tabular}{@{}lccccc@{}}
\toprule

\textbf{Metric}
& \textbf{1 sketch}
& \textbf{2 sketches}
& \textbf{3 sketches}
& \textbf{5 sketches}
& \textbf{10 sketches}
\\

\midrule

Actor DINO$\uparrow$
& \textbf{0.69}
& \underline{0.66}
& 0.64
& 0.60
& 0.52
\\

Identity retrieval$\uparrow$
& \textbf{0.88}
& \underline{0.83}
& 0.80
& 0.69
& 0.55
\\

Selective change$\uparrow$
& \textbf{0.63}
& \underline{0.60}
& 0.59
& 0.57
& 0.55
\\

\bottomrule
\end{tabular}%
}

\end{table}

\begin{table}[!htb]
\centering
\ifshowedits\color{edadd}\fi
\caption{\textbf{User study}: ratings (1--5) and preference for ours. AWI vs.\ Direct 2F. Best in \textbf{bold}, second best \underline{underlined}.}
\vspace{-7.5pt}
\label{tab:user_study}

\scriptsize
\renewcommand{\arraystretch}{0.85}
\definecolor{usergreen}{HTML}{D6ECFA}

\resizebox{\columnwidth}{!}{%
\begin{tabular}{@{}llcccc}
\toprule
\textbf{Scale}
& \textbf{Criterion}
& \textbf{Ours}
& \textbf{DrawVideo}
& \textbf{VACE}
& \textbf{Pref.}
\\
\midrule

\multirow{5}{*}{Within-shot}
& Character$\uparrow$
& \textbf{4.94}
& 2.06
& \underline{2.28}
& \cellcolor{usergreen}\textbf{94.4\%}
\\
& Action$\uparrow$
& \textbf{4.61}
& 1.33
& \underline{2.06}
& \cellcolor{usergreen}\textbf{94.4\%}
\\
& Progression$\uparrow$
& \textbf{4.83}
& 1.28
& \underline{2.89}
& \cellcolor{usergreen}\textbf{100.0\%}
\\
& Naturalness$\uparrow$
& \textbf{4.50}
& 1.17
& \underline{2.72}
& \cellcolor{usergreen}\textbf{94.4\%}
\\
& Stability$\uparrow$
& \textbf{4.39}
& \underline{1.78}
& 1.67
& \cellcolor{usergreen}\textbf{88.9\%}
\\[2pt]

\hdashline
\noalign{\vskip 2pt}

\multirow{4}{*}{Cross-shot}
& Identity$\uparrow$
& \textbf{4.06}
& \underline{2.22}
& 1.56
& \cellcolor{usergreen}\textbf{77.8\%}
\\
& Next-shot$\uparrow$
& \textbf{4.50}
& \underline{1.56}
& 1.50
& \cellcolor{usergreen}\textbf{94.4\%}
\\
& Preservation$\uparrow$
& \textbf{4.44}
& \underline{1.78}
& 1.56
& \cellcolor{usergreen}\textbf{94.4\%}
\\
& Narrative$\uparrow$
& \textbf{4.94}
& \underline{2.50}
& 1.33
& \cellcolor{usergreen}\textbf{100.0\%}
\\[2pt]

\hdashline
\noalign{\vskip 2pt}

\multirow{2}{*}{Two-scene}
& Coherence$\uparrow$
& \textbf{4.50}
& \underline{1.78}
& 1.56
& \cellcolor{usergreen}\textbf{94.4\%}
\\
& Quality$\uparrow$
& \textbf{4.78}
& \underline{2.28}
& 1.78
& \cellcolor{usergreen}\textbf{94.4\%}
\\[2pt]

\midrule

\multirow{3}{*}{AWI}
& Overall$\uparrow$
& \multicolumn{2}{c}{
  \cellcolor{usergreen}\textbf{AWI 94.4\%}}
& \multicolumn{2}{c}{Direct 2F 5.6\%}
\\
& Progression$\uparrow$
& \multicolumn{2}{c}{
  \cellcolor{usergreen}\textbf{AWI 88.9\%}}
& \multicolumn{2}{c}{Direct 2F 11.1\%}
\\
& Weaker$\downarrow$
& \multicolumn{2}{c}{
  \cellcolor{usergreen}\textbf{AWI 5.6\%}}
& \multicolumn{2}{c}{Direct 2F 94.4\%}
\\

\bottomrule
\end{tabular}%
}
\end{table}

\begin{table}[!t]
\color{blue}
\centering
\caption{\textbf{Selective scene change and identity preservation}, with reference-conditioned baselines. Best in \textbf{bold}, second \underline{underlined}.}
\vspace{-7.5pt}%

\label{tab:selective_change}

\scriptsize
\setlength{\tabcolsep}{10.0pt}
\renewcommand{\arraystretch}{1.05}

\resizebox{\columnwidth}{!}{%
\begin{tabular}{@{}lccc}%
\toprule

\textbf{Metric / Dataset}
& \textbf{VACE}
& \textbf{Phantom}
& \cellcolor{skylocal}\textbf{Ours}
\\

\midrule

Selective change - AI-Gen$\uparrow$
& 0.59
& \underline{0.61}
& \cellcolor{skylocal}\textbf{0.68}
\\

Selective change - AnimeS$\uparrow$
& 0.54
& \underline{0.57}
& \cellcolor{skylocal}\textbf{0.60}
\\

Selective change - Self-C$\uparrow$
& 0.55
& \underline{0.59}
& \cellcolor{skylocal}\textbf{0.63}
\\

\midrule

Selective change - Combined$\uparrow$
& 0.56
& \underline{0.59}
& \cellcolor{skylocal}\textbf{0.64}
\\

Reference DINO - Combined$\uparrow$
& 0.49
& \underline{0.63}
& \cellcolor{skylocal}\textbf{0.64}
\\

\bottomrule
\end{tabular}%
}

\end{table}

\begin{table}[!h]
\centering
\caption{\textbf{Storyboard-level evaluation.} One representative metric per category (definitions in the supplementary). CtrlS is ControlSketch-Story; AI-Gen, AnimeS and Self-C are the DrawVideo subsets. Best per dataset in \textbf{bold}, second \underline{underlined}.}
\vspace{-8.0pt}%

\label{tab:compact_storyboard_eval}

\scriptsize
\setlength{\tabcolsep}{2.0pt}
\renewcommand{\arraystretch}{0.92}

\resizebox{\columnwidth}{!}{%
\begin{tabular}{llcccc}
\toprule

\textbf{Data}
& \textbf{Method}
& \makecell{\textbf{Order}\\\textbf{Perc.}$\uparrow$}
& \makecell{\textbf{Story}\\\textbf{Tem.}$\uparrow$}
& \makecell{\textbf{ID-}\\\textbf{Horizon}$\uparrow$}
& \makecell{\textbf{Motion}\\\textbf{Own.}$\uparrow$}
\\

\midrule

\multirow{5}{*}{CtrlS}
& \textcolor{blue}{VACE~\citep{jiang2025vace}}
& \textcolor{blue}{\underline{0.81}}
& \textcolor{blue}{\underline{0.44}}
& \textcolor{blue}{\underline{0.62}}
& \textcolor{blue}{\underline{0.81}}
\\

& \textcolor{blue}{Phantom~\citep{liu2025phantom}}
& \textcolor{blue}{0.61}
& \textcolor{blue}{0.19}
& \textcolor{blue}{0.58}
& \textcolor{blue}{0.76}
\\

& \textcolor{blue}{HunyuanCustom~\citep{hunyuanvideo}}
& \textcolor{blue}{0.62}
& \textcolor{blue}{0.13}
& \textcolor{blue}{0.50}
& \textcolor{blue}{0.66}
\\

& \textcolor{blue}{DrawVid.~\citep{xu2026drawvideo}, sketch per shot}
& \textcolor{blue}{0.50}
& \textcolor{blue}{0.13}
& \textcolor{blue}{0.47}
& \textcolor{blue}{0.80}
\\

\rowcolor{skylocal}
& \textbf{Ours, one sketch}
& \textbf{0.86}
& \textbf{0.49}
& \textbf{0.66}
& \textbf{0.87}
\\

\midrule

\multirow{5}{*}{AI-Gen}
& \textcolor{blue}{VACE~\citep{jiang2025vace}}
& \textcolor{blue}{\underline{0.72}}
& \textcolor{blue}{\underline{0.36}}
& \textcolor{blue}{\underline{0.66}}
& \textcolor{blue}{0.76}
\\

& \textcolor{blue}{Phantom~\citep{liu2025phantom}}
& \textcolor{blue}{0.59}
& \textcolor{blue}{0.18}
& \textcolor{blue}{0.57}
& \textcolor{blue}{\underline{0.77}}
\\

& \textcolor{blue}{HunyuanCustom~\citep{hunyuanvideo}}
& \textcolor{blue}{0.58}
& \textcolor{blue}{0.02}
& \textcolor{blue}{0.47}
& \textcolor{blue}{0.61}
\\

& DrawVid.~\citep{xu2026drawvideo}
& 0.47
& 0.20
& 0.61
& 0.76
\\

\rowcolor{skylocal}
& \textbf{Ours, one sketch}
& \textbf{0.84}
& \textbf{0.48}
& \textbf{0.68}
& \textbf{0.80}
\\

\midrule

\multirow{5}{*}{AnimeS}
& \textcolor{blue}{VACE~\citep{jiang2025vace}}
& \textcolor{blue}{\underline{0.79}}
& \textcolor{blue}{\underline{0.40}}
& \textcolor{blue}{\underline{0.49}}
& \textcolor{blue}{\underline{0.80}}
\\

& \textcolor{blue}{Phantom~\citep{liu2025phantom}}
& \textcolor{blue}{0.64}
& \textcolor{blue}{0.19}
& \textcolor{blue}{\underline{0.49}}
& \textcolor{blue}{0.71}
\\

& \textcolor{blue}{HunyuanCustom~\citep{hunyuanvideo}}
& \textcolor{blue}{0.63}
& \textcolor{blue}{0.16}
& \textcolor{blue}{0.38}
& \textcolor{blue}{0.65}
\\

& DrawVid.~\citep{xu2026drawvideo}
& 0.45
& 0.16
& 0.48
& 0.69
\\

\rowcolor{skylocal}
& \textbf{Ours, one sketch}
& \textbf{0.83}
& \textbf{0.44}
& \textbf{0.55}
& \textbf{0.83}
\\

\midrule

\multirow{5}{*}{Self-C}
& \textcolor{blue}{VACE~\citep{jiang2025vace}}
& \textcolor{blue}{\underline{0.77}}
& \textcolor{blue}{\underline{0.35}}
& \textcolor{blue}{0.56}
& \textcolor{blue}{\underline{0.77}}
\\

& \textcolor{blue}{Phantom~\citep{liu2025phantom}}
& \textcolor{blue}{0.61}
& \textcolor{blue}{0.16}
& \textcolor{blue}{\underline{0.60}}
& \textcolor{blue}{0.64}
\\

& \textcolor{blue}{HunyuanCustom~\citep{hunyuanvideo}}
& \textcolor{blue}{0.60}
& \textcolor{blue}{0.09}
& \textcolor{blue}{0.39}
& \textcolor{blue}{0.62}
\\

& DrawVid.~\citep{xu2026drawvideo}
& 0.49
& 0.05
& 0.54
& 0.58
\\

\rowcolor{skylocal}
& \textbf{Ours, one sketch}
& \textbf{0.83}
& \textbf{0.45}
& \textbf{0.61}
& \textbf{0.84}
\\

\bottomrule
\end{tabular}%
}

\end{table}

\noindent\textbf{Comparison with existing methods.}
\textcolor{blue}{\cref{tab:main_comparison} gathers all baseline families, and two controlled comparisons tell the story. \emph{(i)} With the pipeline fixed, one sketch beats ten on actor DINO ($0.69$ vs.\ $0.52$), identity retrieval ($0.88$ vs.\ $0.55$) and selective change ($0.63$ vs.\ $0.55$; \cref{tab:sketch_budget}), and the scene can change while the character stays (\cref{tab:selective_change}). \emph{(ii)} Given the same $A_1$, our temporal consistency and event completion ($0.95$/$0.75$) beat VACE ($0.91$/$0.72$) and Phantom ($0.87$/$0.62$), though on story alignment we only tie Phantom at $0.29$; storyboard-level results are in \cref{tab:compact_storyboard_eval}.}
\definecolor{oursrow}{HTML}{FFF2B2}
\definecolor{gain}{HTML}{17823B}
\definecolor{loss}{HTML}{C43B3B}
\definecolor{localhead}{HTML}{E9DDF4}
\definecolor{localcol}{HTML}{F7F1FB}
\definecolor{ourslocal}{HTML}{FFE69A}

\definecolor{skyrow}{HTML}{E8F4FC}
\definecolor{skylocal}{HTML}{D6ECFA}

\newcommand{\gdelta}[1]{%
{\fontsize{4.1pt}{4.1pt}\selectfont
\textcolor{gain}{\textbf{(+#1)}}}}

\newcommand{\rdelta}[1]{%
{\fontsize{4.1pt}{4.1pt}\selectfont
\textcolor{loss}{(-#1)}}}

\newcommand{\gdown}[1]{%
{\fontsize{4.1pt}{4.1pt}\selectfont
\textcolor{gain}{\textbf{(-#1)}}}}

\newcommand{\rup}[1]{%
{\fontsize{4.1pt}{4.1pt}\selectfont
\textcolor{loss}{(+#1)}}}
\begin{figure*}[!htb]
\includegraphics[width=\textwidth]{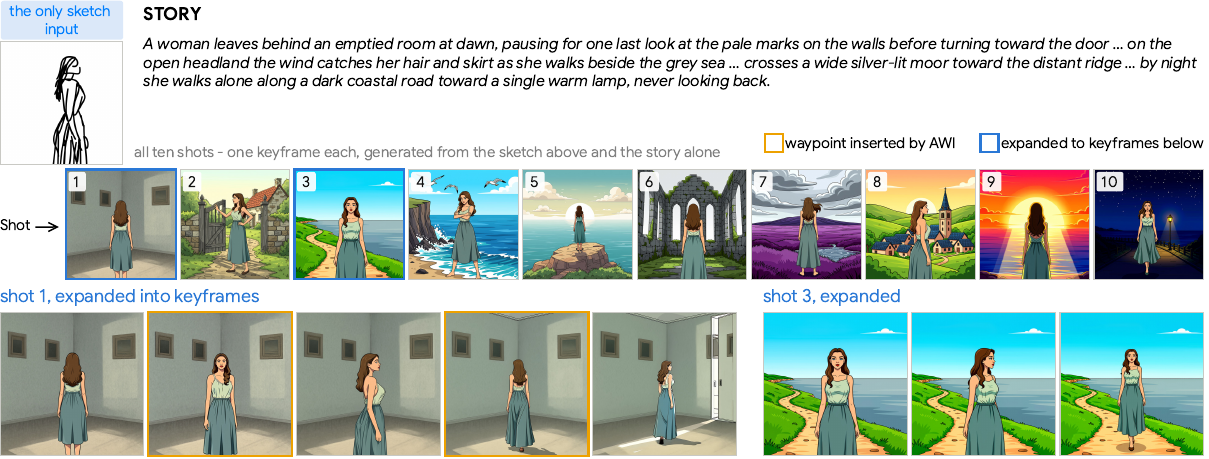}
\vspace{-20.6pt}%
\caption{\capnew{\textbf{A full ten-shot story from one sketch.} One sketch (top left) and a written story are all we start with. Across ten shots, from an emptied room at dawn to a coastal road at night, she stays herself. Below, shots~1 and~3 unfold, AWI's waypoints in amber.}}
\label{fig:qual2}
\end{figure*}
\begin{figure}[!htb]
\vspace{-1.2pt}%
\centering
\includegraphics[width=\linewidth]{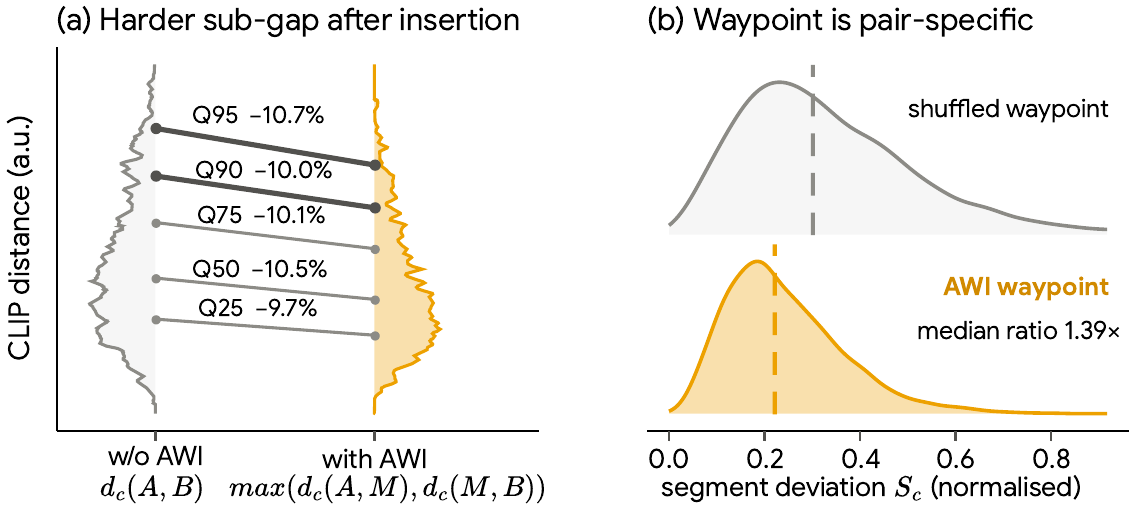}
\vspace{-1.5em}%
\caption{\capnew{\textbf{Does AWI really help?} A good waypoint should ease the jump and belong to its pair. \textbf{(a)}~It eases it: over every AWI transition $(A,B)$ with waypoint $M$, the harder CLIP sub-gap is ${\sim}10\%$ smaller than $d_c(A,B)$ at every quantile. \textbf{(b)}~It belongs: compared with a waypoint shuffled from another transition, ours hugs its own keyframes' path more closely ($S_c$, median $1.39\times$).}}
\label{fig:quant_awi}
\end{figure}
\noindent \textbf{User Study.}
\label{sec:userstudy}
\textcolor{blue}{
\nadd{Along with the experimental evaluations, we also ran a blind, randomised user study with eighteen participants. Participants were asked to compare Ours, DrawVideo~\cite{xu2026drawvideo} and VACE on two-scene sequences, rating each within a shot over different criteria, across shots and over the whole sequence. Regarding AWI, they compared against an equal-length Direct 2F (\cref{tab:user_study}).}
}

\begin{figure}[!htb]
\includegraphics[width=\linewidth]{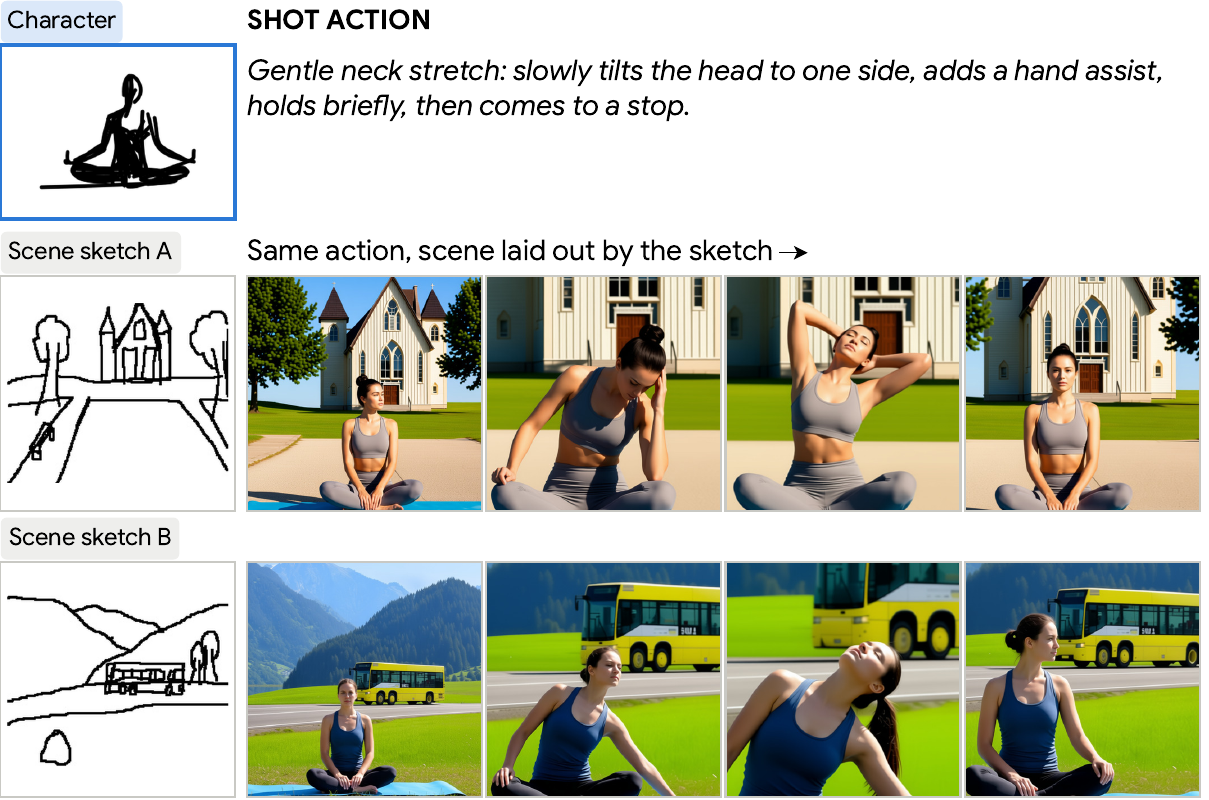}
\vspace{-20.1pt}%
\caption{\textbf{A sketch as a scene layout.} The same neck stretch plays out before a church (A) and by a mountain road (B); with an unrestricted appearance prompt, clothing and hair vary in between.}
\label{fig:sceneedit}
\end{figure}

\begin{figure}[!htb]
\vspace{-1.2pt}%
\includegraphics[width=\linewidth]{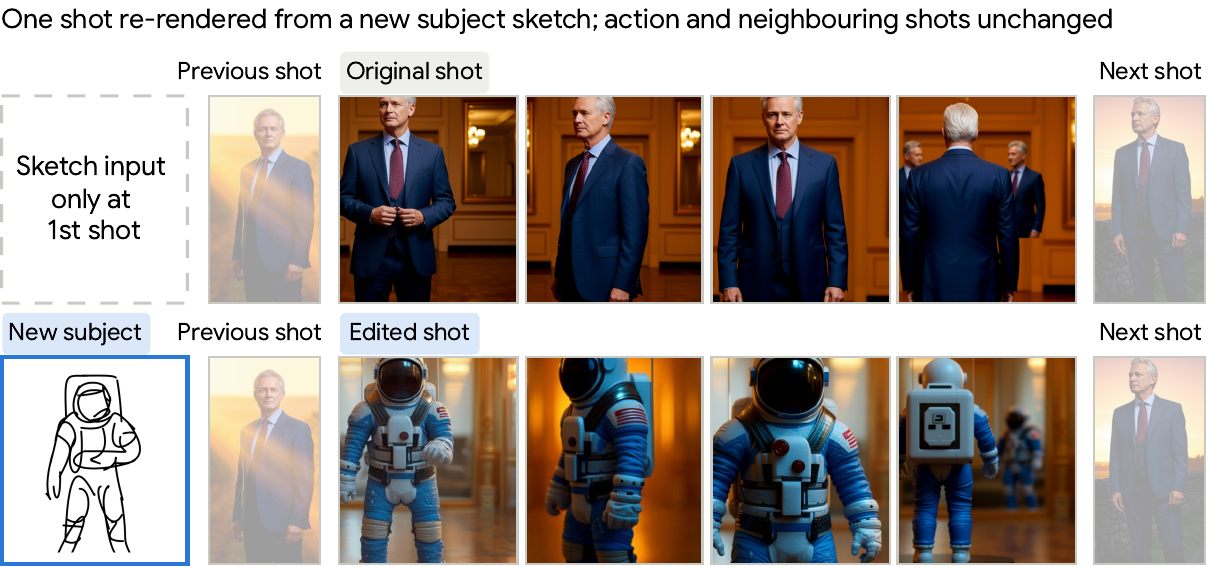}
\vspace{-19.5pt}%
\caption{\capnew{\textbf{A sketch to edit a shot.} From another sketch, the astronaut steps into the man's place (top), facing, turning, standing and walking away just as he did. The story remains coherent.}}
\label{fig:shotedit}
\end{figure}

\noindent\textbf{\nadd{Qualitative comparison.}} \nadd{Within a single shot (\cref{fig:singleshot}), FlipSketch never leaves the line drawing, SketchVideo distorts the face, and DrawVideo ends with two characters; ours carries the action through. Across shots (\cref{fig:qual1}), DrawVideo redraws the character with every fresh sketch and VACE clings to its first frame, while ours plays every action out as written and keeps even the costume's details.} Finally, \cref{fig:qual2} tells a full ten-shot story from one sketch.\\
\definecolor{awicam}{HTML}{0374B3}
\definecolor{awirock}{HTML}{999999}
\definecolor{awirockedge}{HTML}{555555}
\DeclareRobustCommand{\camsym}{\tikz[baseline=-0.6ex]\fill[awicam](-0.6ex,-0.45ex)--(0.6ex,-0.45ex)--(0,0.6ex)--cycle;}
\DeclareRobustCommand{\rocksym}{\tikz[baseline=-0.6ex,xscale=1.1]\filldraw[fill=awirock,draw=awirockedge,line width=0.7pt](0:0.6ex)--(60:0.6ex)--(120:0.6ex)--(180:0.6ex)--(240:0.6ex)--(300:0.6ex)--cycle;}
\begin{figure}[!t]
\vspace{-0.9pt}%
\centering
\includegraphics[width=\linewidth]{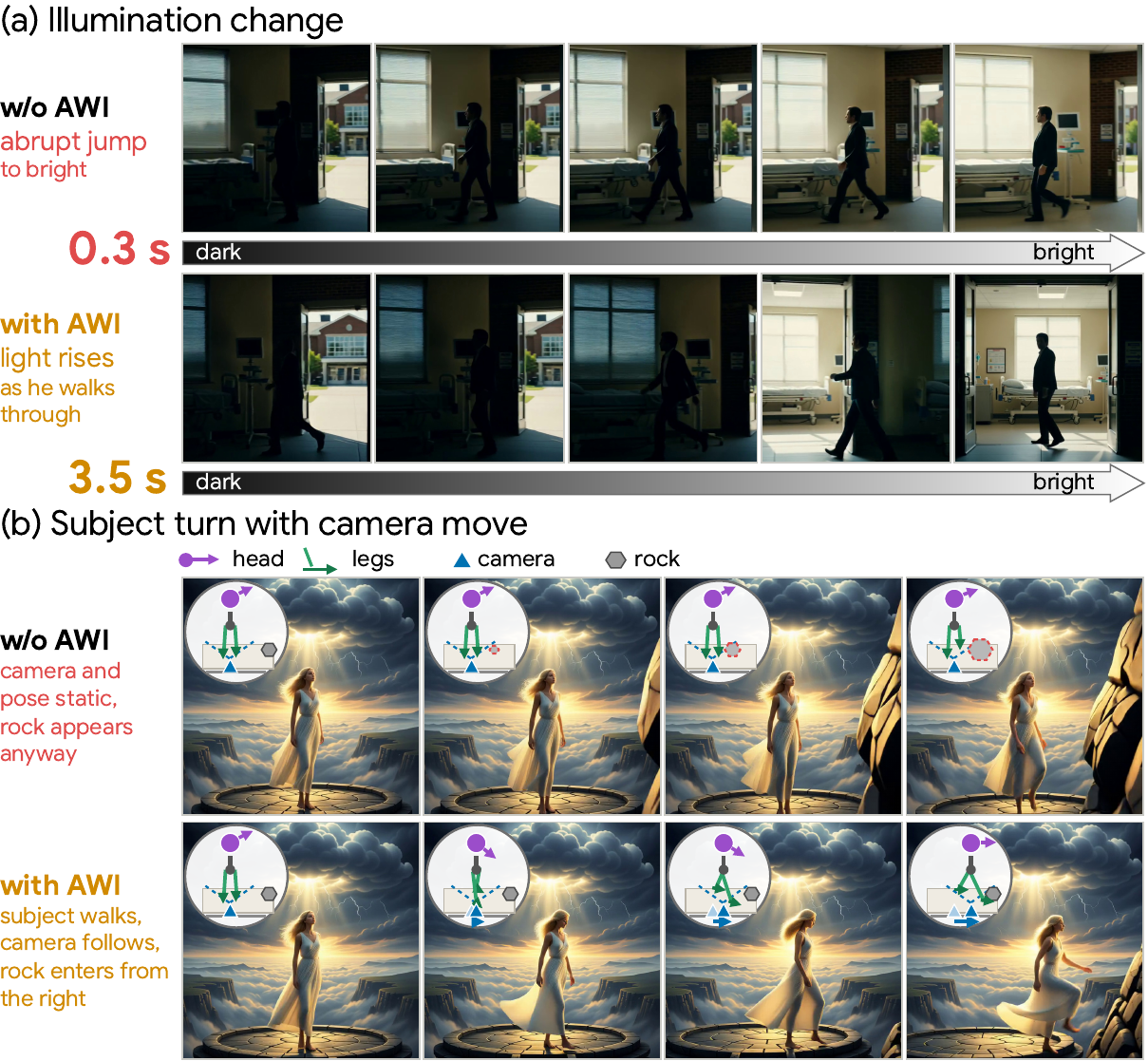}
\vspace{-19.3pt}%
\caption{\capnew{\nadd{\textbf{What AWI changes, visually.} \textbf{(a)~Illumination change.} Without AWI, light floods in from the window within $0.3$\,s; with AWI, it rises over $3.5$\,s as he steps from the dark doorway into a sunlit room. \textbf{(b)~Subject turn with camera move.} The circles track the camera (\camsym) and the rock (\rocksym): without AWI, the camera stays put, yet the rock slides in; with AWI, she walks and turns, the camera follows, and only then does the rock enter. In both, the waypoint is selected from the probe (\cref{sec:awi}).}}}
\label{fig:awi_qual}
\end{figure}
\noindent\textbf{\nadd{Sketch-Guided Scene and Shot Editing.}} \nadd{A sketch can do more than draw the character. Rather than describing a scene in words, one can simply sketch it: in \cref{fig:sceneedit}, the same neck stretch moves from a church among trees to a mountain road, each laid out by a quick drawing. A sketch can even recast a single shot. In \cref{fig:shotedit}, an astronaut steps into the man's place and moves just as he did, while the shots around him stay untouched.}\\
\noindent 

\vspace{-1em}
\noindent\textbf{Ablation Studies.}
\nadd{\cref{tab:ablation} builds the method up one piece at a time. SCA alone already keeps the character across shots (\cref{tab:hyperparameter_sensitivity}). Adding CPI steadies each shot, with temporal LPIPS falling from $0.255$ to $0.163$, while the action stays free to move (\cref{fig:cpi}). AWI then brings the largest gain, lifting event completion from $0.765$ to $0.813$: difficult transitions were exactly where help was missing.}

\begin{table}[!h]
\centering
\caption{\textbf{Component ablation on AI-Generated subset~\citep{xu2026drawvideo}.}}
\vspace{-7.5pt}%
\label{tab:ablation}
\fontsize{7.5pt}{8.5pt}\selectfont
\setlength{\tabcolsep}{5.9pt}
\renewcommand{\arraystretch}{0.9}

\begin{tabular}{l cc cc c c}
\toprule
& \multicolumn{2}{c}{\textbf{Local Video}}
& \multicolumn{2}{c}{\textbf{Consistency}}
& \textbf{Story}
& \textbf{Aux.} \\
\cmidrule(lr){2-3}
\cmidrule(lr){4-5}
\cmidrule(lr){6-6}
\cmidrule(lr){7-7}
\textbf{Configuration}
& \textbf{Ev}$\uparrow$ & \textbf{DC}$\uparrow$
& TC$\uparrow$ & TL$\downarrow$
& S$\uparrow$ & Dyn.P$\uparrow$ \\
\midrule
SCA
& 0.725 & 0.730 & 0.955 & 0.255 & 0.327 & 0.285 \\
$+$ CPI
& 0.765 & 0.748 & \textbf{0.967} & \textbf{0.163} & 0.332 & 0.310 \\
\rowcolor{skylocal}
\textbf{$+$ AWI (Ours)}
& \textbf{0.813} & \textbf{0.776} & 0.959 & 0.165 & \textbf{0.339} & \textbf{0.349} \\
\bottomrule
\end{tabular}
\end{table}

\begin{table}[!htb]
\centering
\ifshowedits\color{edadd}\fi
\caption{\textbf{Hyperparameter sensitivity} on a random subset of AI-Generated stories. Best in \textbf{bold}, second best \underline{underlined}.}
\vspace{-7.5pt}%

\label{tab:hyperparameter_sensitivity}

\scriptsize
\setlength{\tabcolsep}{4pt}
\renewcommand{\arraystretch}{0.9}
\definecolor{hyperblue}{HTML}{D6ECFA}

\resizebox{\columnwidth}{!}{%
\begin{tabular}{@{}llcccc}
\toprule
\textbf{Module}
& \textbf{Setting}
& \multicolumn{4}{c}{\textbf{Evaluation Metrics}}
\\
\midrule

\multirow{4}{*}{SCA}
& \textit{Candidates $N$}
& \textbf{Valid$\uparrow$}
& \textbf{$\iota\uparrow$}
& \textbf{$\xi\uparrow$}
& \textbf{$\nu\uparrow$}
\\
& $1$
& 62.6 & 0.7970 & 0.2695 & \underline{0.4226}
\\
& $2$
& \underline{77.7} & \underline{0.8190} & \underline{0.2712} & 0.4136
\\
& \cellcolor{hyperblue}\textbf{4 (Ours)}
& \cellcolor{hyperblue}\textbf{86.7}
& \cellcolor{hyperblue}\textbf{0.8241}
& \cellcolor{hyperblue}\textbf{0.2726}
& \cellcolor{hyperblue}\textbf{0.4446}
\\[2pt]

\hdashline
\noalign{\vskip 2pt}

\multirow{6}{*}{CPI}
& \textit{Penalty $\Lambda$}
& \textbf{$I_3\downarrow$}
& \textbf{$I_5\downarrow$}
& \multicolumn{2}{c}{\textbf{Avg.$\downarrow$}}
\\
& $0$
& 43.3453
& 13.9268
& \multicolumn{2}{c}{28.6361}
\\
& $2$
& 35.1874
& 11.8378
& \multicolumn{2}{c}{23.5126}
\\
& $100$
& 28.3174
& 8.0649
& \multicolumn{2}{c}{18.1912}
\\
& \cellcolor{hyperblue}\textbf{$\mathbf{10^4}$ (Ours)}
& \cellcolor{hyperblue}\textbf{28.2712}
& \cellcolor{hyperblue}\textbf{7.9724}
& \multicolumn{2}{c}{
  \cellcolor{hyperblue}\textbf{18.1218}}
\\
& $10^5$
& \underline{28.2837}
& \underline{8.0146}
& \multicolumn{2}{c}{\underline{18.1492}}
\\[2pt]

\hdashline
\noalign{\vskip 2pt}

\multirow{4}{*}{AWI}
& \textit{Trigger $\rho_{\mathrm{th}}$}
& \textbf{TL$\downarrow$}
& \textbf{S$\uparrow$}
& \textbf{Ev$\uparrow$}
& \textbf{\#Ins$\downarrow$}
\\
& $0.096$
& \underline{0.3927} & \underline{0.3275} & \underline{0.8226} & 173
\\
& \cellcolor{hyperblue}\textbf{0.120 (Ours)}
& \cellcolor{hyperblue}\textbf{0.3921}
& \cellcolor{hyperblue}\textbf{0.3284}
& \cellcolor{hyperblue}\textbf{0.8232}
& \cellcolor{hyperblue}\underline{150}
\\
& $0.144$
& 0.3937
& 0.3264
& 0.8219
& \textbf{131}
\\[2pt]

\hdashline
\noalign{\vskip 2pt}

\multirow{4}{*}{AWI}
& \textit{Selector}
& \textbf{TL$\downarrow$}
& \textbf{S$\uparrow$}
& \textbf{Ev$\uparrow$}
& \textbf{\#Ins$\downarrow$}
\\
& Geometric
& \underline{0.3935} & \underline{0.3268} & 0.8141 & 150
\\
& Balanced
& 0.3949 & 0.3267 & \underline{0.8216} & 150
\\
& \cellcolor{hyperblue}\textbf{Adaptive (Ours)}
& \cellcolor{hyperblue}\textbf{0.3921}
& \cellcolor{hyperblue}\textbf{0.3284}
& \cellcolor{hyperblue}\textbf{0.8232}
& \cellcolor{hyperblue}150
\\

\bottomrule
\end{tabular}%
}
\end{table}

\noindent\textit{AWI analysis.}
We pose two simple questions in \cref{fig:quant_awi}: does AWI make a difficult transition easier, and is the waypoint specific to that transition? \nadd{The figure affirms both. The harder gap a waypoint leaves shrinks by ${\sim}10\%$ at every quantile (a), and the waypoint sits $1.39\times$ closer to its own keyframes' path than a shuffled one (b), so it is specific to its pair. \cref{fig:awi_qual} shows what this means on screen, and at equal length AWI beats Direct 2F on every metric (\cref{tab:awi_vs_direct}).}
\\
\\

\begin{table}[!t]
\color{blue}
\centering
\caption{\textbf{AWI vs.\ Direct 2F} at equal length (161 frames at 16 FPS, one NVIDIA H200). Best in \textbf{bold}.}
\vspace{-7.5pt}%

\label{tab:awi_vs_direct}

\fontsize{5.2pt}{5.6pt}\selectfont
\setlength{\tabcolsep}{1.2pt}
\renewcommand{\arraystretch}{1.05}

\resizebox{\columnwidth}{!}{%
\begin{tabular}{lcccccccc}
\toprule

\textbf{Method}
& \makecell{\textbf{Final}\\\textbf{SSIM}$\uparrow$}
& \makecell{\textbf{Late}\\\textbf{SSIM}$\uparrow$}
& \makecell{\textbf{DINO}\\\textbf{Align.}$\uparrow$}
& \makecell{\textbf{DINO}\\\textbf{Mono.}$\uparrow$}
& \makecell{\textbf{Motion}\\\textbf{Cov.}$\uparrow$}
& \makecell{\textbf{Freeze}\\$\downarrow$}
& \makecell{\textbf{Time}(s)\\$\downarrow$}
& \makecell{\textbf{VRAM}\\(GiB)$\downarrow$}
\\

\midrule

Direct 2F
& 0.971
& 0.806
& 0.960
& 0.624
& 0.605
& 31.20
& 333.62
& 85.38
\\

\rowcolor{skylocal}
\textbf{AWI}
& \textbf{0.982}
& \textbf{0.835}
& \textbf{0.971}
& \textbf{0.710}
& \textbf{0.715}
& \textbf{21.50}
& \textbf{309.58}
& \textbf{79.26}
\\

\bottomrule
\end{tabular}%
}

\end{table}

%% file: sec/conclusion.tex
\vspace{-1.5em}
\section{Conclusion}
\vspace{-0.5em}
\noindent\textbf{Limitations \& Future Work.}
While a single sketch can guide an evolving story, several possibilities remain unexplored. First, beyond scene specification and character replacement, sketch-guided object removal and restyling could offer finer creative control over video. Second, introducing characters through scene-wise sketches could enable richer interactions beyond a single protagonist. Thirdly, AWI relies on decoded probe frames; exploring latent-space waypoint selection could improve efficiency.

\noindent \textbf{Conclusion.} In this paper, we argued that a sketch can be drawn only once per character, not once per shot. The single drawing governs \emph{who} the character is, and the narrative decides what happens to it, whereas further sketches become optional. This also paves the way for sketch-based editing while keeping the storyboard entirely same. Additionally, it is hard to express a scene in text; one sketch can do so, and such a pipeline can accommodate that. We think this research leaves sketch-guided generation with a broader question: it is not how many sketches to use, but how little drawing a multi-shot story needs if we can transfer that well.

%% file: sec/acknowledgements.tex
\section*{Acknowledgements}
This research is supported by the Arts and Humanities Research Council (AHRC) under the CoSTAR National Lab (grant AH/Y001060/1). We thank the CoSTAR National Lab for providing the support and resources behind this work.

%% file: sec/X_suppl.tex
\clearpage
\setcounter{page}{1}
\maketitlesupplementary

\setcounter{section}{0}
\renewcommand{\thesection}{\Alph{section}}
\renewcommand{\theHsection}{supp.\Alph{section}}
\setcounter{figure}{0}
\renewcommand{\thefigure}{S\arabic{figure}}
\renewcommand{\theHfigure}{supp.\arabic{figure}}
\setcounter{table}{0}
\renewcommand{\thetable}{S\arabic{table}}
\renewcommand{\theHtable}{supp.\arabic{table}}
\setcounter{equation}{0}
\renewcommand{\theequation}{S\arabic{equation}}
\renewcommand{\theHequation}{supp.\arabic{equation}}

\newif\ifsuppdraft
\suppdraftfalse
\ifsuppdraft
  \providecommand{\fillin}[1]{{\leavevmode\color{red}\textbf{[#1]}}}
  \providecommand{\verify}[1]{{\leavevmode\color{red}#1}}
\else
  \providecommand{\fillin}[1]{#1}
  \providecommand{\verify}[1]{#1}
\fi

\definecolor{oursrow}{HTML}{FFF2B2}
\definecolor{temphead}{RGB}{226,236,249}
\definecolor{storyhead}{RGB}{229,242,228}
\definecolor{scenehead}{RGB}{255,241,209}
\definecolor{motionhead}{RGB}{239,228,249}
\definecolor{effhead}{RGB}{250,228,228}
\definecolor{trajsub}{RGB}{214,232,250}
\definecolor{ordersub}{RGB}{220,241,236}
\definecolor{timesub}{RGB}{238,229,248}
\definecolor{horizsub}{RGB}{252,235,218}
\definecolor{couplingsub}{RGB}{221,239,221}
\definecolor{sharedsub}{RGB}{221,238,242}
\definecolor{manifoldsub}{RGB}{242,229,245}
\definecolor{transportsub}{RGB}{250,237,207}
\definecolor{scenerespsub}{RGB}{255,230,190}
\definecolor{identitysub}{RGB}{218,235,249}
\definecolor{resetsub}{RGB}{234,224,247}
\definecolor{cshuman}{RGB}{229,238,250}
\definecolor{csanimal}{RGB}{230,243,232}
\definecolor{cscreature}{RGB}{252,239,215}
\definecolor{cssummary}{RGB}{241,241,241}
\usetikzlibrary{decorations.markings}
\newif\ifsuppawidiag
\IfFileExists{figures/v2/supp_awi_diagnostics.pdf}{\suppawidiagtrue}{\suppawidiagfalse}
\makeatletter
\renewcommand\paragraph{\@startsection{paragraph}{4}{\z@}{1.0ex \@plus 0.4ex \@minus 0.2ex}{-0.8em}{\normalfont\normalsize\bfseries}}
\makeatother

\noindent
This supplementary material follows the order of the main paper.
\begin{itemize}
  \item \cref{sec:supp_method} completes the description of SCA, CPI and AWI.
  \item \cref{sec:supp_impl} lists the implementation details and default hyperparameters.
  \item \cref{sec:supp_data} describes the DrawVideo subsets and how ControlSketch-Story was built.
  \item \cref{sec:supp_eval} gives the baselines, the evaluation protocol and every metric used in the paper.
  \item \cref{sec:supp_full} reports the full storyboard-level results summarised in \cref{tab:compact_storyboard_eval}.
  \item \cref{sec:supp_awi_analysis} details the AWI analysis of \cref{fig:quant_awi}.
  \item \cref{sec:supp_user} describes the user study.
  \item \cref{sec:supp_qual} shows all ten shot anchors and selected derivative keyframes of two stories.
\end{itemize}
Figures, tables and equations of this document are numbered S1, S2, \etc; plain numbers, including citations, refer to the main paper.

\section{Method Details}
\label{sec:supp_method}

\subsection{From Story to Shot-Level Inputs}
\label{sec:supp_decomp}

For a free-form story, Qwen2.5-7B~\cite{qwen2.5-VL} first splits the story intent $G$ into $K$ shots with appearance and story prompts $\{(a_k,s_k)\}_{k=1}^{K}$; on the benchmarks, these shot-wise prompts are taken from the annotations instead. In both cases, Qwen2.5-7B produces everything else the pipeline consumes: the editing prompts $\{z_k^i\}$ that advance the action keyframe by keyframe, the video prompts $\{D_k^i\}$ for the transitions between keyframes, the transfer prompts $p_k=(p_k^{s},p_k^{p},p_k^{j})$ used by SCA for its scene, pose and joint transfers, and a boundary label $b_k$ for every shot after the first. In the single-sketch setting, the sketch $S$ enters exactly once, when $A_1$ is grounded (\cref{sec:sca}); every later visual condition is generated.

The boundary label decides where a new shot anchor comes from. At a scene cut ($b_k=$ scene-cut), SCA returns to the canonical character $\chi$ (\cref{sec:supp_sca}). This is the case of \cref{fig:methodology} of the main paper: a new scene always starts from the drawing's character, never from the previous shot. When shot $k$ instead continues in the same scene ($b_k=$ same-scene), the final keyframe of shot $k-1$ becomes the new anchor $A_k$; an optional re-pose edit can first move it into the opening pose of shot $k$. Within a shot, CPI turns the anchor $I_k^0=A_k$ into derivative keyframes $I_k^1,\ldots,I_k^{m_k}$ (\cref{sec:supp_cpi}), every pair of consecutive keyframes is joined by first--last-frame (FLF) video, with AWI for the difficult pairs (\cref{sec:supp_awi}), and the clips of all shots are concatenated in story order.

\begin{table}[t]
\centering
\caption{\textbf{SCA at one scene cut, step by step.} Each step keeps the best of $N$ tries; the drawing is never consulted again, only its canonical character $\chi$.}
\label{tab:supp_sca_steps}
\vspace{-0.6em}
\footnotesize
\setlength{\tabcolsep}{3pt}
\renewcommand{\arraystretch}{1.12}
\begin{tabular}{@{}c>{\raggedright\arraybackslash}p{0.88\columnwidth}@{}}
\toprule
1 & Scene transfer: sample $N$ edits $\mathcal{E}(\chi,p_k^{s})$ (head crop as second reference); keep $\tilde{A}_k^{s}$ by \cref{eq:supp_sca_select}. \\
2 & Pose transfer: sample $N$ edits $\mathcal{E}(\tilde{A}_k^{s},p_k^{p})$; keep $\tilde{A}_k^{sp}$ by \cref{eq:supp_sca_select}. \\
3 & If step 1 or 2 yields no valid candidate, sample $N$ joint edits $\mathcal{E}(\chi,p_k^{j})$ and keep $\tilde{A}_k^{j}$ by \cref{eq:supp_sca_select}. \\
4 & Return the selected candidate as $A_k$; if nothing is valid, return the highest-ranked candidate. \\
\bottomrule
\end{tabular}
\vspace{-0.8em}
\end{table}

\subsection{Scored Canonical Anchoring (SCA)}
\label{sec:supp_sca}

\paragraph{Canonical character.}
SCA separates the drawn character from its first scene once, through the canonical character $\chi$ and the first-shot background $\beta_1$ on a neutral canvas $\gamma$ (\cref{eq:canonical_pair} of the main paper). If the extracted foreground covers too small a fraction of $A_1$, the canonical construction is rejected rather than allowed to propagate an unreliable identity reference. For Qwen-Image-Edit~\cite{wu2025qwenimagetechnicalreport}, we additionally crop a canonical head region from $\chi$ and pass it as a second identity reference. In the scene transfer $\tilde{A}_k^{s}$ and the joint transfer $\tilde{A}_k^{j}$, $\chi$ is the primary reference. In the pose transfer $\tilde{A}_k^{sp}$, the selected scene-transfer candidate becomes the primary reference, while the head crop remains available as auxiliary identity evidence.

\paragraph{Candidate validity.}
At each transfer stage we sample $N$ candidates $\mathcal{C}=\{C_1,\ldots,C_N\}$ with different random seeds and estimate a foreground mask $M_c$ for each. A candidate is \emph{invalid} if its foreground is missing or negligibly small, or if the editor merely reproduces the character on the neutral canvas instead of placing it in a scene. Otherwise it must satisfy the two tests of the main paper,
\begin{equation}
\iota(C)\geq\tau_\iota,
\qquad
\xi(C)>\psi(c_k,A_1),
\label{eq:supp_sca_valid}
\end{equation}
with $\iota$, $\xi$ and $\nu$ as defined in \cref{eq:sca_scores} of the main paper. The scene test is relative: a candidate must match the target scene $c_k$ better than the first-shot anchor does. This asks directly whether the transfer moved the character into the new scene, and it avoids a global CLIP threshold whose meaning would change from prompt to prompt. Scene departure $\nu$ is used only for ranking, since a large background change is desirable but not, on its own, evidence of a correct transfer.

\paragraph{Selection and fallback.}
Let $v(C)=1$ if $C$ passes the checks above and $v(C)=0$ otherwise, and let $r(C)=\iota(C)+\nu(C)+\xi(C)$ be the unweighted score sum. Candidates are ordered lexicographically, validity first and $r$ second,
\begin{equation}
C^\star=\operatorname*{arg\,max}_{C\in\mathcal{C}}
\big(v(C),\;r(C)\big).
\label{eq:supp_sca_select}
\end{equation}
Every valid candidate ($v=1$) is therefore preferred to every invalid one ($v=0$), and $r$ orders candidates within each group, which is the ranking of the main paper. The same rule is applied after the scene transfer, after the pose transfer and, when it is invoked, after the joint transfer, which is tried whenever the factorised route fails its validity gate, at either the scene-transfer or the pose-transfer stage. If no candidate at all passes \cref{eq:supp_sca_valid}, the highest-ranked one is kept as a degraded fallback, so a story is never interrupted. \cref{tab:supp_sca_steps} summarises the procedure for one scene cut. We also log the grayscale foreground DINO similarity and the pose SSIM of each candidate, but only as diagnostics; neither is a validity criterion in the evaluated configuration.

\paragraph{Number of candidates.}
\cref{tab:hyperparameter_sensitivity} varies $N$. Sampling more candidates mainly raises the share of valid transfers, from $62.6\%$ with one candidate to $77.7\%$ with two and $86.7\%$ with four, while identity $\iota$ and target-scene alignment $\xi$ improve steadily and scene departure $\nu$ is highest at $N=4$. Since every candidate costs one edit, we stop at $N=4$.

\subsection{Chained Presence Injection (CPI)}
\label{sec:supp_cpi}

\begin{figure*}[t]
\centering
\begin{tikzpicture}[
    x=1cm,y=1cm,font=\scriptsize,
    axis/.style={->,line width=0.6pt},
    traj/.style={line width=1.0pt},
    chord/.style={line width=0.6pt,gray},
    guide/.style={dashed,line width=0.5pt},
    endpt/.style={circle,fill=black,inner sep=1.4pt},
    cand/.style={circle,fill=red!75!black,inner sep=1.3pt},
    pick/.style={circle,draw=blue!70!black,line width=0.9pt,fill=blue!12,inner sep=2.6pt},
    ttl/.style={font=\small},
    note/.style={align=center,text width=3.45cm}
]
\begin{scope}[xshift=0cm]
  \draw[axis] (0,0) -- (3.45,0) node[below,xshift=-2pt] {$t/T$};
  \draw[axis] (0,0) -- (0,2.25);
  \node[rotate=90] at (-0.62,1.05) {endpoint reach $\pi$};
  \draw (-0.06,1) -- (0.06,1) node[left=3pt] {$\tfrac12$};
  \draw (-0.06,2) -- (0.06,2) node[left=3pt] {$1$};
  \draw[traj,domain=0:3.15,samples=80] plot (\x,{2*(1-exp(-2.2*\x))});
  \draw[guide] (0,1) -- (0.315,1) -- (0.315,0);
  \draw[guide] (1.575,0) -- (1.575,1.937);
  \node[cand] at (0.315,1) {};
  \node[pick] at (1.575,1.937) {};
  \node[below] at (0.315,-0.02) {$\pi{=}\tfrac12$};
  \node[below] at (1.575,-0.02) {$t_{\mathrm{time}}$};
  \node[ttl] at (1.6,2.6) {(a) Half the clock};
  \node[note] at (1.6,-0.85) {front-loaded motion: at half the\\ time, the probe is almost at $I_b$};
\end{scope}
\begin{scope}[xshift=4.3cm]
  \draw[chord] (0,0) -- (3.15,0);
  \draw[traj,domain=0:3.15,samples=80,
        postaction={decorate},
        decoration={markings,
          mark=at position 0.13 with {\node[cand]{};},
          mark=at position 0.30 with {\node[cand]{};},
          mark=at position 0.50 with {\coordinate (Parc);},
          mark=at position 0.72 with {\node[cand]{};},
          mark=at position 0.88 with {\node[cand]{};}}]
     plot (\x,{9.2*(\x/3.15)*(1-\x/3.15)^1.8});
  \node[pick] at (Parc) {};
  \draw[guide] (Parc) -- (Parc |- 0,0);
  \node[above=2pt] at (Parc) {$t_{\mathrm{arc}}$};
  \node[endpt] at (0,0) {}; \node[endpt] at (3.15,0) {};
  \node[below] at (0,-0.02) {$f(I_a)$};
  \node[below] at (3.15,-0.02) {$f(I_b)$};
  \node[below] at (Parc |- 0,-0.02) {$\pi{<}\tfrac12$};
  \node[ttl] at (1.575,2.6) {(b) Half the travelled path};
  \node[note] at (1.575,-0.85) {arc length counts the detour:\\ half the path $\neq$ half the reach};
\end{scope}
\begin{scope}[xshift=8.6cm]
  \draw[chord] (0,0) -- (3.15,0);
  \draw[traj,domain=0:3.15,samples=60] plot (\x,{1.25*(\x/3.15)*(1-\x/3.15)});
  \foreach \u in {0.15,0.32,0.68,0.85}{\node[cand] at ({3.15*\u},{1.25*\u*(1-\u)}) {};}
  \node[pick] at (1.575,0.3125) {};
  \draw[guide] (1.575,0.3125) -- (1.575,0);
  \node[above=2pt] at (1.575,0.3125) {$t_{\mathrm{geom}}$};
  \node[endpt] at (0,0) {}; \node[endpt] at (3.15,0) {};
  \node[below] at (0,-0.02) {$f(I_a)$};
  \node[below] at (3.15,-0.02) {$f(I_b)$};
  \node[below] at (1.575,-0.02) {$\pi{=}\tfrac12$};
  \node[ttl] at (1.575,2.6) {(c) Half the endpoint reach};
  \node[note] at (1.575,-0.85) {Geometric mode: halve the\\ endpoint-directed progress};
\end{scope}
\begin{scope}[xshift=12.9cm]
  \draw[chord] (0,0) -- (3.15,0);
  \draw[traj,domain=0:3.15,samples=80] plot (\x,{4.5*(\x/3.15)*(1-\x/3.15)*(1.6-\x/3.15)});
  \foreach \u in {0.14,0.30,0.68,0.84}{\node[cand] at ({3.15*\u},{4.5*\u*(1-\u)*(1.6-\u)}) {};}
  \coordinate (Pbal) at (1.575,1.2375);
  \draw[guide] (0,0) -- (Pbal) node[pos=0.62,below right=-1pt] {$d_a$};
  \draw[guide] (3.15,0) -- (Pbal) node[pos=0.62,below left=-1pt] {$d_b$};
  \node[pick] at (Pbal) {};
  \node[above=2pt] at (Pbal) {$t_{\mathrm{bal}}$};
  \node[endpt] at (0,0) {}; \node[endpt] at (3.15,0) {};
  \node[below] at (0,-0.02) {$f(I_a)$};
  \node[below] at (3.15,-0.02) {$f(I_b)$};
  \node[ttl] at (1.575,2.6) {(d) Smallest bottleneck};
  \node[note] at (1.575,-0.85) {Balanced mode: minimise\\ the harder gap $\max(d_a,d_b)$};
\end{scope}
\end{tikzpicture}
\vspace{-0.4em}
\caption{\textbf{Where is the middle of a transition?} Red dots are probe frames and the ringed frame is the one each rule picks. (a) Half the clock is not half the change: when motion is front-loaded, the temporal centre has almost arrived. (b) Half the travelled path still counts the detour, so it can stop short of half the reach. (c) Geometric mode measures progress along the endpoint chord itself and halves that. (d) When the probe strays far from the chord, Balanced mode simply picks the frame whose harder remaining gap is smallest.}
\label{fig:supp_awi_midpoints}
\vspace{-0.6em}
\end{figure*}
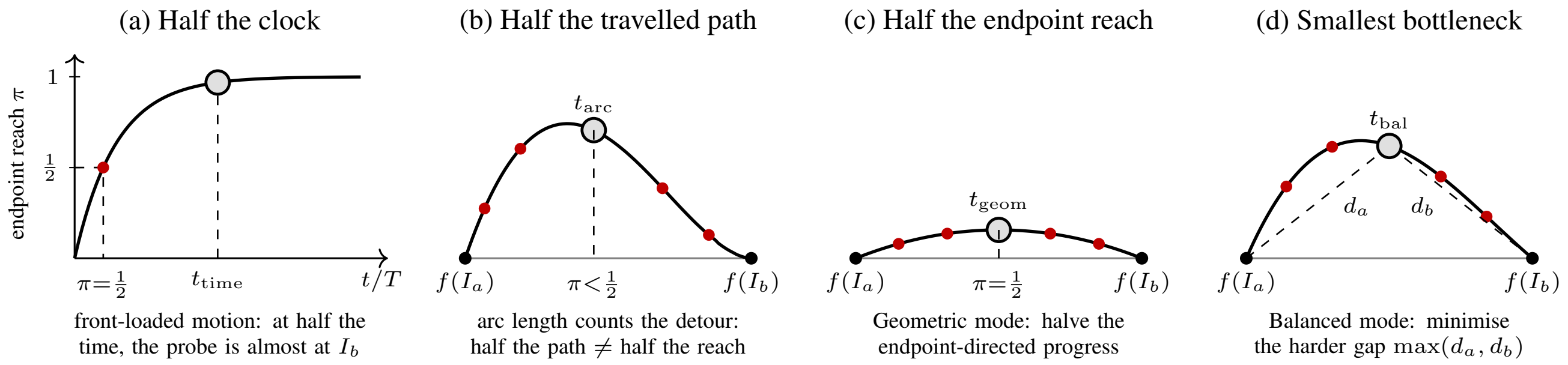

\paragraph{Anchor tokens.}
CPI uses the native multi-image conditioning of Qwen-Image-Edit~\cite{wu2025qwenimagetechnicalreport}. At every hop, the evolving keyframe $I^{i-1}$ is the first reference and the fixed shot anchor $A_k$ the second, so the anchor occupies the final contiguous image-token span $R_k$ of the joint sequence (\cref{fig:cpi_method}). The anchor mask $M_k$ is projected onto the anchor-token grid by spatial max pooling $\mathcal{P}$, giving the character token set $\Omega_k=\{j\in R_k:(\mathcal{P}M_k)_j\geq\tau_{\mathrm{mask}}\}$ of \cref{eq:cpi_omega} in the main paper. Max pooling, rather than average pooling, keeps thin or small character parts (a sword, a tail, a raised hand) represented after projection.

\paragraph{Attention offset.}
For every anchor-background column $j\in R_k/\Omega_k$ the pre-softmax logit receives $\Delta_j=-\Lambda$ (\cref{eq:cpi_mask} of the main paper). With $\Lambda=10^4$ the factor $e^{-\Lambda}$ vanishes numerically, so these columns are effectively removed, whereas anchor-character columns and all non-anchor columns keep their original logits; no positive bias is added. The offset is a column (key) mask: every query, whether from the text, the target latent or either reference, loses direct access to the anchor's background, while the editor itself decides how much to use the anchor's character. The offset is merged with Qwen's native attention mask, applied in all double-stream blocks at every denoising step and, under true classifier-free guidance, in both transformer evaluations. The controller is switched off after each derivative edit, so CPI never affects any other editing call.

\paragraph{Degenerate masks and scope.}
If the projection leaves no active character token, presence selectivity is disabled and the whole anchor stays visible, rather than generation being stopped. CPI suppresses \emph{direct} transformer attention to anchor-background tokens; the upstream visual encoder still receives the anchor image. We therefore describe CPI as control of the anchor's direct attention pathway, not as complete removal of its background.

\paragraph{Penalty strength.}
\cref{tab:hyperparameter_sensitivity} measures how much the anchor's background still leaks into the chain. We regenerate the third and fifth keyframes with the same primary reference, prompt and seed, change only the background behind the anchor, and report the mean absolute pixel difference ($I_3$, $I_5$ and their average). Lower is better: it means that less of the anchor's background reaches the keyframes, and a perfectly selective anchor would give zero. Plain multi-reference editing ($\Lambda=0$) moves the outputs by $28.64$ on average when only the anchor background is swapped. CPI lowers this leakage by $37\%$, to $18.12$ at our setting $\Lambda=10^4$, and reduces it for both keyframes ($I_3$: $43.35\rightarrow28.27$; $I_5$: $13.93\rightarrow7.97$). A mild penalty already helps ($\Lambda=2$: $23.51$), and the effect saturates from $\Lambda=10^2$ onwards ($18.19$, $18.12$ and $18.15$ for $\Lambda=10^2,10^4,10^5$). We therefore use $\Lambda=10^4$, the setting with the lowest leakage, which behaves as a hard mask. The remaining difference is consistent with the scope above: CPI controls only the direct attention pathway.

\subsection{Adaptive Waypoint Insertion (AWI)}
\label{sec:supp_awi}

\paragraph{Why is a midpoint not enough?}
A triggered probe is a generated trajectory, not a uniform interpolation between its endpoints. Its temporal centre need not correspond to half of the intended change: motion may be front-loaded, delayed, or may first move away from the target. Measuring half of the travelled feature-space path does not settle this either, since a trajectory can spend much of its length on off-chord motion that never reduces the remaining gap. \cref{fig:supp_awi_midpoints} illustrates these cases and the two selectors that AWI uses instead: Geometric mode measures endpoint-directed reach, and Balanced mode directly minimises the harder remaining gap (\cref{sec:awi}).

\paragraph{Probe geometry.}
For a triggered pair $(I_a,I_b)$, the FLF probe $\{\mathsf{J}_t\}_{t=1}^{T}$, with $T=F=81$ frames, is analysed in normalised DINOv2~\cite{oquab2023dinov2} feature space with the chord $u=f(I_b)-f(I_a)$, the projected progress $\pi(t)$ and the off-chord residual $\delta(t)$ of \cref{eq:awi_progress,eq:awi_deviation} of the main paper. By construction, $f(\mathsf{J}_t)=f(I_a)$ gives $\pi(t)=0$ and $f(\mathsf{J}_t)=f(I_b)$ gives $\pi(t)=1$, so $\pi(t)=\tfrac12$ means that the \emph{projection} of the probe state lies halfway along the chord; the state itself need not be the feature-space midpoint, because $\delta(t)$ may remain non-zero. Since the probe offers only discrete realised frames, an exact $\pi(t)=\tfrac12$ may not exist, and Geometric mode takes the admissible frame closest to it. This is reliable when off-chord structure is small; when it is large, projected progress alone is insufficient, which is what Balanced mode addresses.

\paragraph{Reliability-weighted endpoint distances.}
Balanced mode measures how hard the two resulting gaps would be, using two representations $r\in\mathcal{M}=\{\mathrm{DINO},\mathrm{CLIP}\}$ with $\ell_2$-normalised embeddings $f_r$ and
\begin{equation}
d^{r}(X,Y)=1-\langle f_r(X),f_r(Y)\rangle .
\label{eq:supp_awi_metric}
\end{equation}
We write $d_a^{r}(t)=d^{r}(\mathsf{J}_t,I_a)$, $d_b^{r}(t)=d^{r}(\mathsf{J}_t,I_b)$ and $d_{ab}^{r}=d^{r}(I_a,I_b)$. The two representations need not describe every probe equally well, so their weights are estimated per transition from three properties of the probe. Directional monotonicity asks whether the distance from $I_a$ grows while the distance to $I_b$ shrinks,
\begin{equation}
\theta_{\mathrm{mono}}^{r}
=\operatorname{clip}_{[0,1]}\!\left[\tfrac12\big(\operatorname{corr}_{S}(d_a^{r},t)-\operatorname{corr}_{S}(d_b^{r},t)\big)\right],
\label{eq:supp_awi_mono}
\end{equation}
where $\operatorname{corr}_{S}$ is the Spearman correlation. With $\widehat d_a^{r}$ the min--max normalised source-distance trajectory, temporal smoothness and traversed span are
\begin{align}
\theta_{\mathrm{smooth}}^{r}
&=\Big(1+10\,\operatorname{std}\big(\Delta^2\widehat d_a^{r}\big)\Big)^{-1},
\nonumber\\
\theta_{\mathrm{span}}^{r}
&=\operatorname{clip}_{[0,1]}\!\left[\frac{\max_t d_a^{r}(t)-\min_t d_a^{r}(t)}{d_{ab}^{r}}\right].
\label{eq:supp_awi_stats}
\end{align}
Their product gives the reliability and, after normalisation, the weight,
\begin{equation}
\tilde w_r=\theta_{\mathrm{mono}}^{r}\,\theta_{\mathrm{smooth}}^{r}\,\theta_{\mathrm{span}}^{r},
\qquad
w_r=\frac{\tilde w_r}{\sum_{r'\in\mathcal{M}}\tilde w_{r'}} .
\label{eq:supp_awi_reliability}
\end{equation}
If every reliability degenerates to zero, we fall back to DINOv2. After independently range-normalising each representation's endpoint trajectories into $\bar d_x^{r}(t)$, $x\in\{a,b\}$, these weights enter the Balanced objective of \cref{eq:awi_bal} of the main paper. A representation that follows a particular probe poorly therefore contributes little to that probe's bottleneck.

\paragraph{Admissible set $\mathcal{H}$.}
Both modes choose from the same admissible set. We exclude the outer $15\%$ of the probe, so that a waypoint cannot lie too close to either endpoint, and keep frames whose Laplacian-variance sharpness is at least $0.4$ times the probe median, so that a blurred frame never becomes a conditioning endpoint. Admissibility is deliberately endpoint-free: a useful intermediate state is expected to differ from both endpoints, so endpoint identity similarity is recorded as a diagnostic only and never used to reject a frame. If the sharpness filter removes every frame, selection falls back to the guarded interior.

\paragraph{Waypoint mode gate.}
The gate looks at the probe as a whole. With $e_t$ the DINOv2 embedding of $\mathsf{J}_t$ and $\bar e$ their mean, the rows of $C=[e_1-\bar e,\ldots,e_T-\bar e]^\top\in\mathbb{R}^{T\times D}$ are the mean-centred embeddings, and $\sigma_1\geq\sigma_2$ are the two leading singular values of its SVD $C=U\Sigma V^\top$. Their ratio $\kappa=\sigma_2/\sigma_1$ measures how strongly the trajectory occupies a second direction: a small $\kappa$ means an approximately one-dimensional traversal, a larger $\kappa$ stronger secondary variation. With the fixed threshold $\kappa_{\mathrm{th}}=0.35$, straighter probes go to Geometric mode and more curved ones to Balanced mode (\cref{eq:awi_gate} of the main paper). Both the candidate statistics and $\kappa$ come from the already rendered probe, so choosing the mode costs no extra video pass.

\paragraph{Insertion and cost.}
For an untriggered pair ($\rho_{ab}\leq\rho_{\mathrm{th}}$) the ordinary FLF clip is kept. When AWI fires, that same FLF pass becomes the probe. The selected frame $I_\star=\mathsf{J}_{t^\star}$ is used directly as a new conditioning endpoint; it is never synthesised separately. We then render $(I_a,I_\star)$ and $(I_\star,I_b)$ as two FLF generations, each with the full $F=81$-frame budget (about $5$\,s at 16 FPS), and drop the duplicated waypoint frame when the two clips are joined, giving $2F-1=161$ frames. A triggered pair thus costs three video passes (one probe, two final sub-transitions) and an untriggered pair one. At equal output length, AWI is still faster and lighter than Direct~2F: $309.6$\,s and $79.3$\,GiB against $333.6$\,s and $85.4$\,GiB for 161 frames on one NVIDIA H200 (\cref{tab:awi_vs_direct}).

\paragraph{Alternative midpoint rules.}
Our implementation also exposes two simpler rules, kept for analysis (\cref{fig:supp_awi_midpoints}a,b). The \emph{temporal midpoint} $t_{\mathrm{time}}=\lceil T/2\rceil$ halves the probe's clock time and implicitly assumes uniform progress. A turn, zoom, reveal or pose change can, however, happen mostly before or after the temporal centre, so $t_{\mathrm{time}}$ may already be much closer in state to one endpoint than to the other. The \emph{arc-length midpoint} follows the cumulative feature-space path,
\begin{align}
s(t)&=\sum_{u=2}^{t}\big\lVert f(\mathsf{J}_u)-f(\mathsf{J}_{u-1})\big\rVert_2,
\nonumber\\
t_{\mathrm{arc}}&=\operatorname*{arg\,min}_{t\in\mathcal{H}}\left|\frac{s(t)}{s(T)}-\frac12\right|,
\label{eq:supp_awi_arc}
\end{align}
which adapts to non-uniform speed and halves the \emph{travelled} feature motion. Path length, however, does not distinguish motion toward the target from detours: camera excursions or temporary state changes all add to $s(t)$, so half the path can be well short of, or beyond, half the reach. Geometric mode removes both the temporal and the path-length parameterisation by measuring progress along the chord, and Balanced mode goes further when the chord itself is a poor description of the probe.

\paragraph{Trigger and selector sensitivity.}
In \cref{tab:hyperparameter_sensitivity}, lowering the trigger from $\rho_{\mathrm{th}}=0.120$ to $0.096$ inserts $15\%$ more waypoints ($173$ \vs $150$) with no gain, while raising it to $0.144$ saves $13\%$ of insertions ($131$) at a small cost in temporal LPIPS, story alignment and event completion. At the same $150$ insertions, the adaptive gate is better than either mode alone on all three metrics, which supports routing each probe by its shape.

\section{Implementation Details}
\label{sec:supp_impl}

\begin{table}[t]
\centering
\caption{\textbf{Default settings.} One configuration produces every result in the paper. \cref{tab:hyperparameter_sensitivity} varies $N$, $\Lambda$, $\rho_{\mathrm{th}}$ and the AWI selector around these values.}
\label{tab:supp_defaults}
\vspace{-0.6em}
\footnotesize
\setlength{\tabcolsep}{3pt}
\renewcommand{\arraystretch}{1.06}
\begin{tabular}{@{}lll@{}}
\toprule
\textbf{Stage} & \textbf{Setting} & \textbf{Value} \\
\midrule
Story & decomposition LLM & Qwen2.5-7B \\
Grounding & model & FLUX.1-dev + Canny \\
Editing & anchors, keyframes & distilled Qwen-Image-Edit \\
Video & FLF model & Wan2.2 + distilled LoRA \\
 & frames per pass $F$ & 81 \\
 & frame rate & 16 FPS \\
 & pixel budget & $\approx832\times480$ (sketch aspect) \\
\midrule
SCA & candidates per stage $N$ & 4 \\
 & identity threshold $\tau_\iota$ & 0.69 \\
 & scores & DINOv2 ($\iota,\nu$), CLIP ($\xi$) \\
\midrule
CPI & background penalty $\Lambda$ & $10^{4}$ \\
 & token threshold $\tau_{\mathrm{mask}}$ & 0.30 \\
\midrule
AWI & trigger $\rho_{\mathrm{th}}$ (DINOv2) & 0.120 \\
 & mode gate $\kappa_{\mathrm{th}}$ & 0.35 \\
 & admissible set $\mathcal{H}$ & outer $15\%$ excluded \\
 & sharpness filter & $\geq0.4\times$ probe median \\
 & selector & adaptive (\cref{sec:supp_awi}) \\
\bottomrule
\end{tabular}
\vspace{-0.8em}
\end{table}

\cref{tab:supp_defaults} lists the models and default settings used for every result in the paper. All models are used frozen, off the shelf. FLUX.1-dev~\cite{flux2024} with Canny conditioning grounds the sketch into $A_1$. Distilled Qwen-Image-Edit~\cite{wu2025qwenimagetechnicalreport} performs every anchor transfer of SCA and every keyframe edit of CPI. A distilled LoRA of Wan2.2~\cite{wan2025wan} renders every FLF transition, including the AWI probes, with $F=81$ frames per pass at 16 FPS. Videos use a pixel budget of about $832\times480$, with width and height snapped to the aspect ratio of the input sketch. DINOv2~\cite{oquab2023dinov2} and CLIP~\cite{radford2021learningclip} provide the SCA scores and the AWI distances. The candidates of SCA use different random seeds. Timings in the paper are measured on a single NVIDIA H200.

\section{Datasets}
\label{sec:supp_data}

\subsection{DrawVideo Subsets}
\label{sec:supp_drawvideo_data}

We use the three multi-shot subsets released with DrawVideo~\cite{xu2026drawvideo}: Self-Collected (20 sequences, 201 shots), AnimeShooter~\cite{animeshooter} (96 sequences, 932 shots) and AI-Generated (10 sequences, 100 shots), 126 sequences and 1{,}233 shots in total (\cref{tab:controlsketch_story}). Each shot keeps the original organisation, with aligned \texttt{sketch}, \texttt{static\_prompt} and \texttt{story} entries. DrawVideo uses every shot's sketch. In our single-sketch setting, only the first sketch of each sequence is given to the generator and all later shot sketches are withheld, so the narratives stay the same while the visual supervision drops from one sketch per shot to one sketch per sequence.

\paragraph{Scope of the paired comparison.}
Some of these video-derived shots contain several characters, or subjects that the first sketch does not show. We keep such sequences unchanged rather than filtering them. DrawVideo receives a sketch of exactly these shots, whereas our method must infer their content from the shared text alone. No source video frame is used as a reconstruction target. Shot control (LP, CL, E; \cref{sec:supp_video_metrics}) is scored only where a method was given a sketch: on the first shot for ours, and on every shot, against that shot's own sketch, for DrawVideo. These two averages therefore cover different shots and are not a matched comparison. All other measures are computed on every shot of both methods, against the shared annotations. The comparison thus measures generation under two different sketch budgets, not recovery of the original footage.

\subsection{ControlSketch-Story}
\label{sec:supp_controlsketch}

\begin{table}[t]
\centering
\caption{\textbf{ControlSketch-Story at a glance.} 40 character classes in three tiers, ten shots per story and a single drawing for each; the DrawVideo subsets, by contrast, supply one sketch for every shot.}
\label{tab:controlsketch_story}
\vspace{-0.6em}
\scriptsize
\setlength{\tabcolsep}{1.8pt}
\renewcommand{\arraystretch}{1.08}
\begin{tabular}{@{}
    >{\raggedright\arraybackslash}p{0.18\columnwidth}
    >{\centering\arraybackslash}p{0.068\columnwidth}
    >{\centering\arraybackslash}p{0.075\columnwidth}
    >{\raggedright\arraybackslash}p{0.612\columnwidth}
    @{}}
\toprule[1.0pt]
\textbf{Subject tier} & \textbf{\#Cls.} & \textbf{\#Stor.} & \textbf{Character classes} \\
\midrule
\rowcolor{cshuman}
\textbf{Humanoid} & \textbf{8} & \textbf{79} &
angel, astronaut, robot, woman, child, man, mermaid, yoga \\
\rowcolor{csanimal}
\textbf{Expressive animal} & \textbf{17} & \textbf{84} &
cat, dog, rabbit, bear, horse, kangaroo, squirrel, deer, giraffe, elephant, lion, tiger, zebra, camel, cow, sheep, pig \\
\rowcolor{cscreature}
\textbf{Other creature} & \textbf{15} & \textbf{44} &
crab, fish, dragon, parrot, flamingo, duck, octopus, dolphin, whale, shark, lobster, spider, butterfly, bee, ant \\
\midrule[0.7pt]
\rowcolor{cssummary}
\multicolumn{2}{@{}l}{\textbf{ControlSketch-Story}} &
\multicolumn{2}{l@{}}{\textbf{207 stories} $\boldsymbol{\cdot}$ \textbf{2,070 shots} $\boldsymbol{\cdot}$ \textbf{1 sketch per story}} \\
\midrule[0.55pt]
\multicolumn{2}{@{}l}{AI-Generated~\cite{xu2026drawvideo}} &
\multicolumn{2}{l@{}}{10 stories $\boldsymbol{\cdot}$ 100 shots $\boldsymbol{\cdot}$ 1 sketch per shot} \\
\multicolumn{2}{@{}l}{AnimeShooter~\cite{xu2026drawvideo}} &
\multicolumn{2}{l@{}}{96 stories $\boldsymbol{\cdot}$ 932 shots $\boldsymbol{\cdot}$ 1 sketch per shot} \\
\multicolumn{2}{@{}l}{Self-Collected~\cite{xu2026drawvideo}} &
\multicolumn{2}{l@{}}{20 stories $\boldsymbol{\cdot}$ 201 shots $\boldsymbol{\cdot}$ 1 sketch per shot} \\
\bottomrule[1.0pt]
\end{tabular}
\vspace{-0.8em}
\end{table}

\paragraph{Motivation and source.}
Existing multi-shot sketch benchmarks attach a separate structural condition to every shot, usually derived from finished frames. ControlSketch-Story instead poses the setting of our paper: one native drawing establishes the subject once, and the narrative carries it through every later shot. We build it from the native vector sketches of ControlSketch~\cite{du2026teaching,arar2025swiftsketch}, keeping 207 sketches across 40 character classes in three tiers (\cref{tab:controlsketch_story}).

\paragraph{Story construction.}
Each sketch $S$ is expanded into one ten-shot narrative
\begin{equation}
\mathcal{Y}=\{(a_1,s_1),\ldots,(a_{10},s_{10})\},
\end{equation}
where $a_k$ describes the appearance and scene of shot $k$ and $s_k$ its local story, following the annotation format of~\cite{xu2026drawvideo}. Every story thus pairs one unique sketch with ten appearance prompts and ten story prompts, giving 2{,}070 shot-level annotations for only 207 visual conditions.

\paragraph{Annotation procedure.}
ControlSketch provides no narratives, so the stories were written with Claude Opus 4.8 in an interactive environment, as stated in the main paper. We first fixed the target protocol with a storyboard example from the Self-Collected subset~\cite{xu2026drawvideo}, together with the required directory structure and file format. Initial ControlSketch samples were processed and inspected by hand to settle the expected narrative progression, the shot-wise appearance descriptions, the local story descriptions and the output structure. The same procedure was then applied to the remaining sketches in three independently initialised sessions, each first given the same example-driven context; the model thus executed a fixed protocol rather than defining the task. Finally, the authors checked every story along these four aspects, edited it where needed and approved it.

\paragraph{Organisation.}
For compatibility with the common multi-shot interface, every story uses the layout \texttt{sample\_id/\{sketch, static\_prompt, story\}/}, where \texttt{static\_prompt} and \texttt{story} each hold ten shot-aligned text files. The \texttt{sketch} folder also holds ten shot-aligned files, but only for format compatibility: all ten are identical copies of the source drawing, $S_1=\cdots=S_{10}=S$, and our method consumes this condition once, at the start of the story.

\paragraph{Evaluation protocol.}
ControlSketch-Story is evaluated strictly in the single-sketch setting. No independently drawn condition is ever supplied for a later shot, since that would reintroduce exactly the supervision the benchmark removes. DrawVideo, which requires a sketch per shot, receives the repeated copies of the same drawing (\cref{sec:supp_baselines}). All methods are scored with the same metrics as on the DrawVideo subsets.

\section{Evaluation Protocol and Metrics}
\label{sec:supp_eval}

\subsection{Baselines}
\label{sec:supp_baselines}

\cref{tab:supp_baselines} lists what every compared method receives. The grouping mirrors \cref{tab:main_comparison}. Single-shot sketch-to-video methods see one shot at a time. Reference-conditioned video models receive our grounded first frame $A_1$ together with the same per-shot prompts, which isolates what happens after grounding. DrawVideo receives a sketch for every shot. Our sketch-budget study (\cref{tab:sketch_budget}) keeps the whole pipeline fixed and only varies how many \emph{distinct} shot sketches it receives. It uses 18 ten-shot stories from the DrawVideo subsets, six from each, whose every shot has its own dataset sketch. Two sketches go to shots 1 and 6, three to shots 1, 6 and 10, five to shots 1, 3, 6, 8 and 10, and ten to every shot. The positions are frozen per story and moved to a nearby scene boundary where one exists (\eg shots 1 and 7). A sketched shot is grounded from its own sketch into a fresh anchor, from which CPI generates its derivative keyframes; every other shot keeps SCA anchoring. The study compares the resulting storyboards, before video rendering.

\begin{table}[t]
\centering
\caption{\textbf{What each method is given.} The reference-conditioned models start from our own grounded frame; only ours, however, stops at a single drawing for the whole story.}
\label{tab:supp_baselines}
\vspace{-0.6em}
\scriptsize
\setlength{\tabcolsep}{2.5pt}
\renewcommand{\arraystretch}{1.1}
\begin{tabular}{@{}>{\raggedright\arraybackslash}p{0.40\columnwidth}>{\raggedright\arraybackslash}p{0.37\columnwidth}>{\raggedright\arraybackslash}p{0.17\columnwidth}@{}}
\toprule
\textbf{Method} & \textbf{Visual input} & \textbf{Generates} \\
\midrule
FlipSketch~\cite{flipsketch}, VidSketch~\cite{vidsketch} & the shot's sketch & one shot \\
SketchVideo-1 / -2~\cite{sketchvideo} & the shot's keyframe sketch(es) & one shot \\
Wan2.2~\cite{wan2025wan} (P) / (S+P) & none / the shot's sketch & one shot \\
StoryDiffusion~\cite{storydiffusion} + Wan2.2 I2V & a character reference & keyframes $\rightarrow$ I2V \\
VACE~\cite{jiang2025vace}, Phantom~\cite{liu2025phantom}, HunyuanCustom~\cite{hunyuanvideo} & our grounded $A_1$ & shot by shot \\
DrawVideo~\cite{xu2026drawvideo} & a sketch for every shot (on CtrlS: the same sketch, repeated) & full story \\
Ours, $n$ sketches (\cref{tab:sketch_budget}) & $n\in\{1,2,3,5,10\}$ distinct shot sketches & storyboard \\
\rowcolor{oursrow}
\textbf{Ours} & \textbf{one sketch} & \textbf{full story} \\
\bottomrule
\end{tabular}
\vspace{-0.8em}
\end{table}

\subsection{Video-Level Metrics}
\label{sec:supp_video_metrics}

The video-level metrics of \cref{tab:main_comparison,tab:ablation} follow the evaluation protocol of DrawVideo~\cite{xu2026drawvideo} and are computed per shot and averaged. Let $S$ be the shot's sketch, $V_0$ the first frame of the shot and $\{V_t\}$ its sampled frames. \emph{Shot control} compares $S$ with $V_0$ through LPIPS (LP, lower is better), CLIP image similarity (CL) and edge F1 (E), the harmonic mean of the precision and recall between the Canny edges of $S$ and $V_0$; it is scored only on shots for which the method received a sketch (\cref{sec:supp_drawvideo_data}). \emph{Consistency} averages the CLIP similarity (TC) and the LPIPS (TL, lower is better) between $V_0$ and every sampled frame; legitimate motion also raises TL, so it is read together with TC. \emph{Story alignment} is the CLIP text--image similarity between the static appearance text and $V_0$ (St), and between the story text and every sampled frame (S). \emph{Local video quality} measures whether the requested events happen: event completion (Ev) is the fraction of predefined events matched in the shot, and dynamic control (DC) combines the event success rate, the event order rate and the matching confidence with weights $0.4$, $0.3$ and $0.3$. The auxiliary dynamic progression score (Dyn.P, \cref{tab:ablation}) rewards observable change over a shot as $0.4\,\bar\Delta_{\mathrm{adj}}+0.3\,\Delta_{\mathrm{long}}+0.3\,C$, with the mean adjacent-frame CLIP change $\bar\Delta_{\mathrm{adj}}$, the first-to-last-frame change $\Delta_{\mathrm{long}}$ and the fraction $C$ of adjacent changes above a threshold.

\subsection{Metrics of the Controlled Studies}
\label{sec:supp_study_metrics}

\paragraph{Sketch budget and selective change (\cref{tab:sketch_budget,tab:selective_change}).}
These are storyboard metrics, computed on the anchors and keyframes rather than on videos. \emph{Actor DINO}~$\uparrow$ is the mean within-story DINOv2 similarity between foreground-isolated character representations across shots. \emph{Identity retrieval}~$\uparrow$ is the mean reciprocal rank of the correct story's canonical character among the identities of all competing stories. \emph{Selective change}~$\uparrow$ measures whether scene transitions change the background more than the character, using foreground and background feature differences. \emph{Reference DINO}~$\uparrow$ is the DINOv2 similarity between the generated character and the fixed first-shot character reference.

\paragraph{Hyperparameter sensitivity (\cref{tab:hyperparameter_sensitivity}).}
The study runs on a random subset of the AI-Generated stories. For SCA, Valid is the percentage of SCA selections that pass the validity checks of \cref{eq:supp_sca_valid}, and $\iota$, $\xi$, $\nu$ are the scores of \cref{eq:sca_scores} of the main paper for the selected candidates. For CPI, $I_3$ and $I_5$ are background-intervention sensitivities: the mean absolute pixel difference between two third (fifth) keyframes generated with the same primary reference, prompt and seed but different anchor backgrounds; Avg.\ is their mean, and lower is better (\cref{sec:supp_cpi}). For AWI, TL, S and Ev are the video-level metrics of \cref{sec:supp_video_metrics}, and \#Ins is the number of waypoints inserted over these stories.

\paragraph{AWI \vs Direct 2F (\cref{tab:awi_vs_direct}).}
Direct~2F renders the same transition from $I_a$ to $I_b$ without a waypoint, at the same total length as AWI ($2F-1=161$ frames at 16 FPS). \emph{Final SSIM}~$\uparrow$ is the structural similarity of the last generated frame to the intended endpoint keyframe, and \emph{Late SSIM}~$\uparrow$ averages the same endpoint SSIM over the late part of the transition. \emph{DINO Align.}~$\uparrow$ is the DINOv2 similarity of the final generated state to the intended endpoint. \emph{DINO Mono.}~$\uparrow$ is the fraction of temporal steps that make non-reversing progress toward the target in DINO feature space. \emph{Motion Cov.}~$\uparrow$ is the fraction of temporal intervals that contain detectable motion, and \emph{Freeze}~$\downarrow$ is the longest run of motion inactivity, in frames. Time and VRAM are measured for generating a 161-frame transition on one NVIDIA H200.

\subsection{Storyboard-Level Metrics}
\label{sec:supp_storyboard_metrics}

\begin{table}[t]
\centering
\caption{\textbf{Five questions, five metric families.} Each family probes one property of a single-sketch story and is most closely tied to one component. \cref{tab:compact_storyboard_eval} reports one representative for each of the first four families, where its Story Tem.\ is Template Cons.; \cref{tab:supp_full} reports them all.}
\label{tab:supp_families}
\vspace{-0.6em}
\scriptsize
\setlength{\tabcolsep}{2.5pt}
\renewcommand{\arraystretch}{1.12}
\begin{tabular}{@{}>{\raggedright\arraybackslash}p{0.25\columnwidth}>{\raggedright\arraybackslash}p{0.40\columnwidth}ccc@{}}
\toprule
\textbf{Family} & \textbf{Question} & \textbf{Probes} & \textbf{\#} & \textbf{Defs.} \\
\midrule
\rowcolor{temphead} Temporal organisation & Do keyframes advance the action in order? & CPI & 16 & \cref{tab:supp_def_temporal} \\
\rowcolor{storyhead} Story structure & Do different shots remain one story? & SCA, CPI & 19 & \cref{tab:supp_def_story} \\
\rowcolor{scenehead} Scene \& identity & Does the character persist while scenes change? & SCA & 11 & \cref{tab:supp_def_scene} \\
\rowcolor{motionhead} Spatial \& motion & Does the change belong to the character? & CPI, AWI & 3 & \cref{tab:supp_def_motion} \\
\rowcolor{effhead} Supervision efficiency & What does each user sketch buy? & --- & 5 & \cref{tab:supp_def_motion} \\
\bottomrule
\end{tabular}
\vspace{-0.8em}
\end{table}

The storyboard-level metrics of \cref{tab:compact_storyboard_eval,tab:supp_full} evaluate the generated storyboard keyframes, \ie the anchors and derivative keyframes, and are grouped into the five families of \cref{tab:supp_families}. \cref{tab:supp_def_temporal,tab:supp_def_story,tab:supp_def_scene,tab:supp_def_motion} define every metric and sit next to the results of their family in \cref{sec:supp_full}; arrows give the preferred direction.

\begin{table*}[t]
\centering
\caption{\textbf{Every storyboard-level metric, side by side.} On the three DrawVideo subsets, each pair compares ours (shaded) with DrawVideo~\cite{xu2026drawvideo} (DV), which is given a sketch for every shot; the better of the two is in \textbf{bold}. On ControlSketch-Story (CtrlS), the column reports ours; the baselines are compared there on the representative metrics of \cref{tab:compact_storyboard_eval}. Metrics are defined in \cref{sec:supp_storyboard_metrics}.}
\label{tab:supp_full}
\vspace{-0.6em}
\scriptsize
\setlength{\tabcolsep}{2.6pt}
\renewcommand{\arraystretch}{0.98}
\begin{minipage}[t]{0.497\textwidth}\centering
\begin{tabular}[t]{@{\hspace{2pt}}lccccccc@{\hspace{2pt}}}
  \toprule
  \multirow{2}{*}{\textbf{Metric}} & \multicolumn{2}{c}{\textbf{AI-Gen}} & \multicolumn{2}{c}{\textbf{AnimeS}} & \multicolumn{2}{c}{\textbf{Self-C}} & \textbf{CtrlS} \\
  \cmidrule(lr){2-3}\cmidrule(lr){4-5}\cmidrule(lr){6-7}\cmidrule(l{2pt}r{2pt}){8-8}
  & \cellcolor{oursrow}Ours & DV & \cellcolor{oursrow}Ours & DV & \cellcolor{oursrow}Ours & DV & \cellcolor{oursrow}Ours \\
  \midrule
  \rowcolor{temphead}\multicolumn{8}{@{\hspace{2pt}}l}{\textbf{Temporal organisation}} \\
  \rowcolor{trajsub!55}\multicolumn{8}{@{\hspace{2pt}}l}{\textit{Trajectory geometry}} \\
  Path Str.\,$\uparrow$ & \cellcolor{oursrow}\textbf{.309} & .194 & \cellcolor{oursrow}\textbf{.289} & .192 & \cellcolor{oursrow}\textbf{.298} & .198 & \cellcolor{oursrow}.331 \\
  Turn Ang.\,$\downarrow$ & \cellcolor{oursrow}\textbf{108.86} & 121.38 & \cellcolor{oursrow}\textbf{109.62} & 122.27 & \cellcolor{oursrow}\textbf{109.00} & 122.65 & \cellcolor{oursrow}106.19 \\
  \rowcolor{ordersub!55}\multicolumn{8}{@{\hspace{2pt}}l}{\textit{Order decodability}} \\
  Order Perc.\,$\uparrow$ & \cellcolor{oursrow}\textbf{.844} & .474 & \cellcolor{oursrow}\textbf{.826} & .453 & \cellcolor{oursrow}\textbf{.830} & .485 & \cellcolor{oursrow}.860 \\
  Top-5\% Ord.\,$\uparrow$ & \cellcolor{oursrow}\textbf{.510} & .060 & \cellcolor{oursrow}\textbf{.463} & .042 & \cellcolor{oursrow}\textbf{.522} & .035 & \cellcolor{oursrow}.556 \\
  Qwen-$\tau$\,$\uparrow$ & \cellcolor{oursrow}\textbf{.399} & .130 & \cellcolor{oursrow}\textbf{.355} & .298 & \cellcolor{oursrow}\textbf{.339} & .269 & \cellcolor{oursrow}.237 \\
  Qwen-Exact\,$\uparrow$ & \cellcolor{oursrow}\textbf{.090} & .020 & \cellcolor{oursrow}\textbf{.124} & .072 & \cellcolor{oursrow}\textbf{.059} & .040 & \cellcolor{oursrow}.074 \\
  IVL-$\tau$\,$\uparrow$ & \cellcolor{oursrow}\textbf{.359} & .076 & \cellcolor{oursrow}\textbf{.318} & .265 & \cellcolor{oursrow}\textbf{.349} & .224 & \cellcolor{oursrow}.202 \\
  IVL-Exact\,$\uparrow$ & \cellcolor{oursrow}\textbf{.060} & .040 & \cellcolor{oursrow}\textbf{.081} & .056 & \cellcolor{oursrow}\textbf{.069} & .059 & \cellcolor{oursrow}.052 \\
  \rowcolor{timesub!55}\multicolumn{8}{@{\hspace{2pt}}l}{\textit{Progress dynamics}} \\
  Fwd. Prog.\,$\uparrow$ & \cellcolor{oursrow}\textbf{.935} & .825 & \cellcolor{oursrow}\textbf{.942} & .810 & \cellcolor{oursrow}\textbf{.944} & .795 & \cellcolor{oursrow}.947 \\
  Mono. Prog.\,$\uparrow$ & \cellcolor{oursrow}\textbf{.708} & .600 & \cellcolor{oursrow}\textbf{.703} & .598 & \cellcolor{oursrow}\textbf{.676} & .591 & \cellcolor{oursrow}.747 \\
  Reach. Marg.\,$\uparrow$ & \cellcolor{oursrow}\textbf{.049} & -.004 & \cellcolor{oursrow}\textbf{.056} & -.012 & \cellcolor{oursrow}\textbf{.068} & -.013 & \cellcolor{oursrow}.072 \\
  Pseudo-$\rho$\,$\uparrow$ & \cellcolor{oursrow}\textbf{.250} & .227 & \cellcolor{oursrow}\textbf{.227} & .213 & \cellcolor{oursrow}.153 & \textbf{.302} & \cellcolor{oursrow}.238 \\
  GeoTime-$\rho$\,$\uparrow$ & \cellcolor{oursrow}\textbf{.272} & .170 & \cellcolor{oursrow}\textbf{.297} & .292 & \cellcolor{oursrow}\textbf{.315} & .237 & \cellcolor{oursrow}.292 \\
  \rowcolor{horizsub!55}\multicolumn{8}{@{\hspace{2pt}}l}{\textit{Long-horizon structure}} \\
  Horizon AUC\,$\uparrow$ & \cellcolor{oursrow}\textbf{.685} & .535 & \cellcolor{oursrow}\textbf{.604} & .589 & \cellcolor{oursrow}.561 & \textbf{.577} & \cellcolor{oursrow}.668 \\
  Path-$\tau$\,$\uparrow$ & \cellcolor{oursrow}\textbf{.700} & .500 & \cellcolor{oursrow}\textbf{.553} & .410 & \cellcolor{oursrow}.317 & \textbf{.350} & \cellcolor{oursrow}.325 \\
  Nbr. Purity\,$\uparrow$ & \cellcolor{oursrow}\textbf{.290} & .270 & \cellcolor{oursrow}\textbf{.257} & .241 & \cellcolor{oursrow}\textbf{.207} & .201 & \cellcolor{oursrow}.268 \\
  \rowcolor{scenehead}\multicolumn{8}{@{\hspace{2pt}}l}{\textbf{Scene \& identity control}} \\
  \rowcolor{scenerespsub!55}\multicolumn{8}{@{\hspace{2pt}}l}{\textit{Scene responsiveness}} \\
  Scene Sel.\,$\uparrow$ & \cellcolor{oursrow}\textbf{.381} & .327 & \cellcolor{oursrow}\textbf{.467} & .442 & \cellcolor{oursrow}\textbf{.453} & .428 & \cellcolor{oursrow}.516 \\
  \rowcolor{identitysub!55}\multicolumn{8}{@{\hspace{2pt}}l}{\textit{Identity persistence}} \\
  ID-Horizon\,$\uparrow$ & \cellcolor{oursrow}\textbf{.676} & .605 & \cellcolor{oursrow}\textbf{.550} & .476 & \cellcolor{oursrow}\textbf{.611} & .544 & \cellcolor{oursrow}.657 \\
  Late-ID\,$\uparrow$ & \cellcolor{oursrow}\textbf{.646} & .597 & \cellcolor{oursrow}\textbf{.565} & .473 & \cellcolor{oursrow}\textbf{.621} & .557 & \cellcolor{oursrow}.662 \\
  ID-Rank\,$\uparrow$ & \cellcolor{oursrow}\textbf{.732} & .718 & \cellcolor{oursrow}\textbf{.418} & .226 & \cellcolor{oursrow}\textbf{.547} & .315 & \cellcolor{oursrow}.485 \\
  ID Half-Life\,$\uparrow$ & \cellcolor{oursrow}\textbf{2.284} & .757 & \cellcolor{oursrow}\textbf{.474} & .371 & \cellcolor{oursrow}\textbf{.589} & .377 & \cellcolor{oursrow}.911 \\
  \rowcolor{resetsub!55}\multicolumn{8}{@{\hspace{2pt}}l}{\textit{Selective scene reset}} \\
  Reset Sel.\,$\uparrow$ & \cellcolor{oursrow}\textbf{.557} & .532 & \cellcolor{oursrow}\textbf{.589} & .555 & \cellcolor{oursrow}\textbf{.610} & .608 & \cellcolor{oursrow}.535 \\
  Sel. Reset\,$\uparrow$ & \cellcolor{oursrow}\textbf{.201} & .035 & \cellcolor{oursrow}\textbf{.425} & .397 & \cellcolor{oursrow}.462 & \textbf{.463} & \cellcolor{oursrow}.206 \\
  Sel. Change\,$\uparrow$ & \cellcolor{oursrow}\textbf{.890} & .750 & \cellcolor{oursrow}\textbf{.919} & .776 & \cellcolor{oursrow}\textbf{1.006} & .787 & \cellcolor{oursrow}.962 \\
  Shift-ID\,$\uparrow$ & \cellcolor{oursrow}\textbf{.087} & .031 & \cellcolor{oursrow}\textbf{-.052} & -.178 & \cellcolor{oursrow}\textbf{-.025} & -.147 & \cellcolor{oursrow}.009 \\
  CP Surprise\,$\uparrow$ & \cellcolor{oursrow}\textbf{.048} & .043 & \cellcolor{oursrow}\textbf{.134} & .090 & \cellcolor{oursrow}\textbf{.114} & .109 & \cellcolor{oursrow}.064 \\
  Reset Ang.\,$\downarrow$ & \cellcolor{oursrow}\textbf{38.74} & 41.62 & \cellcolor{oursrow}\textbf{35.33} & 39.02 & \cellcolor{oursrow}\textbf{33.04} & 33.13 & \cellcolor{oursrow}41.20 \\
  \bottomrule
\end{tabular}
\end{minipage}\hfill
\begin{minipage}[t]{0.497\textwidth}\centering
\begin{tabular}[t]{@{\hspace{2pt}}lccccccc@{\hspace{2pt}}}
  \toprule
  \multirow{2}{*}{\textbf{Metric}} & \multicolumn{2}{c}{\textbf{AI-Gen}} & \multicolumn{2}{c}{\textbf{AnimeS}} & \multicolumn{2}{c}{\textbf{Self-C}} & \textbf{CtrlS} \\
  \cmidrule(lr){2-3}\cmidrule(lr){4-5}\cmidrule(lr){6-7}\cmidrule(l{2pt}r{2pt}){8-8}
  & \cellcolor{oursrow}Ours & DV & \cellcolor{oursrow}Ours & DV & \cellcolor{oursrow}Ours & DV & \cellcolor{oursrow}Ours \\
  \midrule
  \rowcolor{storyhead}\multicolumn{8}{@{\hspace{2pt}}l}{\textbf{Story structure \& distribution geometry}} \\
  \rowcolor{couplingsub!55}\multicolumn{8}{@{\hspace{2pt}}l}{\textit{Global coupling}} \\
  Mod.\,$\downarrow$ & \cellcolor{oursrow}\textbf{-.004} & .001 & \cellcolor{oursrow}\textbf{.029} & .038 & \cellcolor{oursrow}\textbf{.013} & .032 & \cellcolor{oursrow}.010 \\
  Shot-$\eta^2$\,$\downarrow$ & \cellcolor{oursrow}\textbf{.438} & .652 & \cellcolor{oursrow}.623 & \textbf{.610} & \cellcolor{oursrow}\textbf{.531} & .592 & \cellcolor{oursrow}.536 \\
  Reject Frac.\,$\downarrow$ & \cellcolor{oursrow}\textbf{.800} & 1.000 & \cellcolor{oursrow}\textbf{.982} & .996 & \cellcolor{oursrow}\textbf{.964} & .997 & \cellcolor{oursrow}.958 \\
  Energy Dist.\,$\downarrow$ & \cellcolor{oursrow}\textbf{.544} & .721 & \cellcolor{oursrow}\textbf{.956} & .989 & \cellcolor{oursrow}\textbf{.783} & .938 & \cellcolor{oursrow}.787 \\
  Hub Ratio\,$\uparrow$ & \cellcolor{oursrow}\textbf{1.067} & 1.003 & \cellcolor{oursrow}\textbf{1.042} & 1.000 & \cellcolor{oursrow}\textbf{1.054} & 1.021 & \cellcolor{oursrow}1.128 \\
  Cross-Edge\,$\uparrow$ & \cellcolor{oursrow}\textbf{.903} & .899 & \cellcolor{oursrow}\textbf{.864} & .855 & \cellcolor{oursrow}\textbf{.886} & .867 & \cellcolor{oursrow}.888 \\
  \rowcolor{sharedsub!55}\multicolumn{8}{@{\hspace{2pt}}l}{\textit{Shared structure}} \\
  Template Cons.\,$\uparrow$ & \cellcolor{oursrow}\textbf{.481} & .199 & \cellcolor{oursrow}\textbf{.443} & .160 & \cellcolor{oursrow}\textbf{.453} & .053 & \cellcolor{oursrow}.489 \\
  Story Sep.\,$\uparrow$ & \cellcolor{oursrow}\textbf{.182} & .132 & \cellcolor{oursrow}\textbf{.149} & .129 & \cellcolor{oursrow}\textbf{.170} & .134 & \cellcolor{oursrow}.165 \\
  \rowcolor{manifoldsub!55}\multicolumn{8}{@{\hspace{2pt}}l}{\textit{Manifold coherence}} \\
  Grass. Align.\,$\uparrow$ & \cellcolor{oursrow}\textbf{.094} & .037 & \cellcolor{oursrow}\textbf{.021} & .015 & \cellcolor{oursrow}\textbf{.027} & .004 & \cellcolor{oursrow}.023 \\
  Manifold AUC\,$\uparrow$ & \cellcolor{oursrow}\textbf{.093} & .043 & \cellcolor{oursrow}\textbf{.021} & .013 & \cellcolor{oursrow}\textbf{.025} & .006 & \cellcolor{oursrow}.025 \\
  Proc. Align.\,$\uparrow$ & \cellcolor{oursrow}\textbf{.639} & .536 & \cellcolor{oursrow}\textbf{.607} & .512 & \cellcolor{oursrow}\textbf{.640} & .508 & \cellcolor{oursrow}.600 \\
  Basis Cov.\,$\uparrow$ & \cellcolor{oursrow}\textbf{.381} & .316 & \cellcolor{oursrow}\textbf{.290} & .244 & \cellcolor{oursrow}\textbf{.340} & .270 & \cellcolor{oursrow}.320 \\
  \rowcolor{transportsub!55}\multicolumn{8}{@{\hspace{2pt}}l}{\textit{Transport geometry}} \\
  Geo. Gap\,$\uparrow$ & \cellcolor{oursrow}\textbf{.761} & .199 & \cellcolor{oursrow}\textbf{.309} & .184 & \cellcolor{oursrow}\textbf{.198} & .101 & \cellcolor{oursrow}.582 \\
  TC-MRR\,$\uparrow$ & \cellcolor{oursrow}\textbf{.458} & .359 & \cellcolor{oursrow}\textbf{.397} & .360 & \cellcolor{oursrow}.314 & \textbf{.329} & \cellcolor{oursrow}.392 \\
  TC-R@1\,$\uparrow$ & \cellcolor{oursrow}\textbf{.263} & .163 & \cellcolor{oursrow}\textbf{.180} & .142 & \cellcolor{oursrow}.099 & \textbf{.105} & \cellcolor{oursrow}.184 \\
  W-Path Str.\,$\uparrow$ & \cellcolor{oursrow}\textbf{.137} & .104 & \cellcolor{oursrow}\textbf{.121} & \textbf{.121} & \cellcolor{oursrow}.107 & \textbf{.109} & \cellcolor{oursrow}.113 \\
  W-Turn\,$\downarrow$ & \cellcolor{oursrow}\textbf{116.50} & 119.25 & \cellcolor{oursrow}\textbf{119.00} & 120.41 & \cellcolor{oursrow}119.49 & \textbf{118.79} & \cellcolor{oursrow}117.99 \\
  W-Accel.\,$\downarrow$ & \cellcolor{oursrow}\textbf{1.697} & 1.728 & \cellcolor{oursrow}\textbf{1.722} & 1.725 & \cellcolor{oursrow}1.722 & \textbf{1.718} & \cellcolor{oursrow}1.711 \\
  Bridge Perc.\,$\uparrow$ & \cellcolor{oursrow}\textbf{.559} & .542 & \cellcolor{oursrow}\textbf{.518} & .516 & \cellcolor{oursrow}.508 & \textbf{.526} & \cellcolor{oursrow}.536 \\
  \rowcolor{motionhead}\multicolumn{8}{@{\hspace{2pt}}l}{\textbf{Spatial \& motion control}} \\
  Motion Own.\,$\uparrow$ & \cellcolor{oursrow}\textbf{.801} & .758 & \cellcolor{oursrow}\textbf{.831} & .690 & \cellcolor{oursrow}\textbf{.839} & .576 & \cellcolor{oursrow}.865 \\
  Motion Loc.\,$\uparrow$ & \cellcolor{oursrow}\textbf{.930} & .915 & \cellcolor{oursrow}\textbf{.929} & .919 & \cellcolor{oursrow}\textbf{.952} & .930 & \cellcolor{oursrow}.844 \\
  Actor Enrich.\,$\uparrow$ & \cellcolor{oursrow}1.571 & \textbf{1.677} & \cellcolor{oursrow}\textbf{2.070} & 1.778 & \cellcolor{oursrow}\textbf{1.997} & 1.452 & \cellcolor{oursrow}1.972 \\
  \rowcolor{effhead}\multicolumn{8}{@{\hspace{2pt}}l}{\textbf{Supervision efficiency}} \\
  Sketch Comp.\,$\uparrow$ & \cellcolor{oursrow}\textbf{$10\!\times$} & $1\!\times$ & \cellcolor{oursrow}\textbf{$9.71\!\times$} & $1\!\times$ & \cellcolor{oursrow}\textbf{$10.05\!\times$} & $1\!\times$ & \cellcolor{oursrow}$10\!\times$ \\
  Sem.\ Yield (Qwen)\,$\uparrow$ & \cellcolor{oursrow}\textbf{45.23} & 5.093 & \cellcolor{oursrow}\textbf{47.48} & 4.273 & \cellcolor{oursrow}\textbf{52.38} & 4.581 & \cellcolor{oursrow}39.68 \\
  Sem.\ Yield (IVL)\,$\uparrow$ & \cellcolor{oursrow}\textbf{46.75} & 4.798 & \cellcolor{oursrow}\textbf{45.85} & 4.698 & \cellcolor{oursrow}\textbf{47.80} & 4.806 & \cellcolor{oursrow}45.33 \\
  QAC (Qwen)\,$\uparrow$ & \cellcolor{oursrow}\textbf{7.537} & .849 & \cellcolor{oursrow}\textbf{7.914} & .712 & \cellcolor{oursrow}\textbf{8.729} & .763 & \cellcolor{oursrow}6.614 \\
  QAC (IVL)\,$\uparrow$ & \cellcolor{oursrow}\textbf{7.792} & .800 & \cellcolor{oursrow}\textbf{7.641} & .783 & \cellcolor{oursrow}\textbf{7.967} & .801 & \cellcolor{oursrow}7.554 \\
  \bottomrule
\end{tabular}
\end{minipage}
\vspace{-0.6em}
\end{table*}

\paragraph{Common notation.}
A story has $K$ ordered shots; shot $k$ has the anchor $I_k^0$ and the derivative keyframes $I_k^1,\ldots,I_k^{m_k}$, as in \cref{sec:supp_decomp}. We use normalised DINO features of the foreground character ($z^{\mathrm{char}}$), an identity crop ($z^{\mathrm{id}}$), the background ($z^{\mathrm{bg}}$) and the full frame ($z^{\mathrm{full}}$), together with an RMBG foreground mask. Within a shot, $e_0,\ldots,e_n$ are the character states $z^{\mathrm{char}}$ of its keyframes in order, and $d_{\cos}(x,y)=1-x^\top y$. Shot $k$ is also represented by the empirical distribution $P_k=(m_k+1)^{-1}\sum_{t}\delta_{z^{\mathrm{full}}_{k,t}}$, compared with the sliced-Wasserstein distance $\mathrm{SW}$ (identical seeded projections for all methods) or, where stated, the exact $W_2$. At a scene cut, $\Delta^{\mathrm{bg}}$ and $\Delta^{\mathrm{id}}$ are the background and identity cosine distances across the cut. Shot- and transition-level scores are first averaged into one value per story, and we report the mean over stories, descriptively and without significance claims. A small $\epsilon$ guards every denominator.

\paragraph{Frozen settings.}
The random seed is 1234. Primary $\mathrm{SW}$ comparisons use 128 projections, and the transport residual and velocity metrics use 64 projections with 24 quantile samples. The exchangeability test uses 150 permutations at $\alpha=0.05$, selective reset uses pooled 95th-percentile thresholds, and motion localisation uses 200 translated-mask nulls. Grassmann alignment uses rank 2, and the shared-basis and Procrustes metrics use rank 3. The two VLM judges, Qwen3-VL and InternVL, are run independently.

\newcommand{\supprowhead}[2]{\rowcolor{#2}\multicolumn{2}{@{\hspace{2pt}}l}{\textit{#1}} \\}
\newcommand{\suppdefhead}{\toprule \textbf{Metric} & \textbf{Definition} \\ \midrule}

\section{Full Storyboard-Level Results}
\label{sec:supp_full}

\cref{tab:supp_full} lists every storyboard-level metric. Across the three DrawVideo subsets, ours is better in 149 of the 162 paired comparisons (54 metrics $\times$ 3 subsets), with one tie. Ten of the remaining twelve are on Self-Collected, and nine of those measure the long-range geometry of the shot sequence. The four representative metrics of \cref{tab:compact_storyboard_eval} also rank ours first against all four baselines on every dataset, 16 cases out of 16.

\paragraph{Does one sketch cost standard quality?}
\cref{tab:main_comparison} first checks the conventional metrics. Six of them (TC, TL, St, S, Ev, DC) are computed on every shot of both methods. On the DrawVideo subsets, ours is better than DrawVideo on all six, from temporal LPIPS ($0.21$ \vs $0.38$) to event completion ($0.81$ \vs $0.78$) and dynamic control ($0.78$ \vs $0.70$). On ControlSketch-Story, where DrawVideo receives the same drawing for every shot, ours is better on five of the six and trails only on static alignment ($0.34$ \vs $0.36$). The shot-control metrics (LP, CL, E) cover different shots for the two methods, our first shot \vs every DrawVideo shot (\cref{sec:supp_drawvideo_data}). Our LPIPS of $0.29$ \vs $0.48$ on the DrawVideo subsets therefore shows that the grounded first shot follows its sketch closely; it is not a claim that later shots follow sketches they never received. Removing nine of every ten sketches thus does not trade away the standard quality objectives of sketch-guided storyboard generation.

\begin{table}[t]
\centering
\caption{\textbf{Temporal organisation.} Do the keyframes move the action forward, in an order that can be read back?}
\label{tab:supp_def_temporal}
\vspace{-0.6em}
\scriptsize
\setlength{\tabcolsep}{2.5pt}
\renewcommand{\arraystretch}{1.13}
\begin{tabular}{@{}>{\raggedright\arraybackslash}p{0.255\columnwidth}>{\raggedright\arraybackslash}p{0.72\columnwidth}@{}}
\suppdefhead
\supprowhead{Trajectory geometry}{trajsub!55}
Path Str.\,$\uparrow$ & $\lVert e_n-e_0\rVert/\sum_t\lVert e_{t+1}-e_t\rVert$: how direct the action path is. \\
Turn Ang.\,$\downarrow$ & Mean angle ($^\circ$) between consecutive steps $v_{t-1},v_t$, $v_t=e_{t+1}-e_t$: local curvature. \\
\supprowhead{Order decodability}{ordersub!55}
Order Perc.\,$\uparrow$ & Fraction of permutations of a shot's keyframes that are no straighter (Path Str.) than the true order. \\
Top-5\% Ord.\,$\uparrow$ & Fraction of shots whose true order is in the top $5\%$ (Order Perc.\ $\geq0.95$). \\
Qwen-$\tau$, IVL-$\tau$\,$\uparrow$ & Kendall's $\tau$ between the true order and the order a VLM (Qwen3-VL, InternVL) reconstructs from the shuffled keyframes and the stage descriptions. \\
Qwen-, IVL-Exact\,$\uparrow$ & Fraction of shots whose order the VLM reconstructs exactly. \\
\supprowhead{Progress dynamics}{timesub!55}
Fwd.\ Prog.\,$\uparrow$ & $\sum_t\max(\alpha_t,0)/\sum_t|\alpha_t|$ with $\alpha_t=(e_{t+1}-e_t)^\top\hat u$ and $\hat u$ the unit direction from $e_0$ to $e_n$: share of endpoint-directed motion that moves forward. \\
Mono.\ Prog.\,$\uparrow$ & Fraction of steps with $d_{\cos}(e_{t+1},e_n)<d_{\cos}(e_t,e_n)$. \\
Reach.\ Marg.\,$\uparrow$ & Mean of $\mathbb{E}_{j\notin\{t,t+1\}}d_{\cos}(e_t,e_j)-d_{\cos}(e_t,e_{t+1})$: the true successor is the easiest state to reach. \\
Pseudo-$\rho$\,$\uparrow$ & Spearman $\rho$ between the shot index and a diffusion-map coordinate of the unordered pairwise $\mathrm{SW}$ shot distances (sign fixed by the first and last shots). \\
GeoTime-$\rho$\,$\uparrow$ & Spearman $\rho$ between the shot index and the shortest-path distance from shot~1 on a connected $k$NN graph of $\mathrm{SW}$ shot distances. \\
\supprowhead{Long-horizon structure}{horizsub!55}
Horizon AUC\,$\uparrow$ & Mean, over prefixes of $h=3,\ldots,K$ shots, of the percentile of the true order among permuted $\mathrm{SW}$ paths. \\
Path-$\tau$\,$\uparrow$ & Kendall's $\tau$ between the true order and the intermediate shots of the shortest first-to-last path on the same graph. \\
Nbr.\ Purity\,$\uparrow$ & Fraction of each shot's nearest shots (by distribution distance) that are its true neighbours $k\pm1$. \\
\bottomrule
\end{tabular}
\vspace{-0.8em}
\end{table}

\paragraph{Is the story temporally organised?}
The temporal block asks for increasingly strict notions of order: a purposeful path (trajectory geometry), a recoverable order (permutation and VLM tests), steady progress toward the endpoint (progress dynamics) and an order that survives the whole story (long-horizon structure). Ours leads on every within-shot temporal metric of every subset; for instance, the true order is in the top $5\%$ of permutations for about half of our shots ($0.46$--$0.52$) and for at most $6\%$ of DrawVideo's. The only exceptions are three story-level orderings on Self-Collected (Pseudo-$\rho$, Horizon AUC and Path-$\tau$). The keyframes thus encode a readable direction of time rather than a set of merely similar states, and ControlSketch-Story, without any later sketch, scores at or above the paired subsets (\eg Order Perc.\ $0.860$).

\begin{table}[t]
\centering
\caption{\textbf{Story structure and distribution geometry.} Do different shots still belong to one story, or drift into islands of their own?}
\label{tab:supp_def_story}
\vspace{-0.6em}
\scriptsize
\setlength{\tabcolsep}{2.5pt}
\renewcommand{\arraystretch}{1.13}
\begin{tabular}{@{}>{\raggedright\arraybackslash}p{0.255\columnwidth}>{\raggedright\arraybackslash}p{0.72\columnwidth}@{}}
\suppdefhead
\supprowhead{Global coupling}{couplingsub!55}
Mod.\,$\downarrow$ & Weighted modularity of the affinity graph $W_{ij}=\max(0,e_i^\top e_j)$ with shots as communities. \\
Shot-$\eta^2$\,$\downarrow$ & $\sum_k (m_k+1)\lVert\mu_k-\mu\rVert^2/\sum_i\lVert e_i-\mu\rVert^2$, with $\mu_k$ the mean of the $m_k+1$ keyframes of shot $k$ and $\mu$ the mean of all: share of variance explained by shot membership. \\
Reject Frac.\,$\downarrow$ & Fraction of shot pairs whose character states an energy-distance permutation test rejects as exchangeable. \\
Energy Dist.\,$\downarrow$ & Mean energy distance $2\,\mathbb{E}\lVert X-Y\rVert-\mathbb{E}\lVert X-X'\rVert-\mathbb{E}\lVert Y-Y'\rVert$ over shot pairs. \\
Hub Ratio\,$\uparrow$ & Mean eigenvector centrality of anchors over that of derivative keyframes, on the same graph. \\
Cross-Edge\,$\uparrow$ & Share of the total affinity $\sum W_{ij}$ on edges between different shots. \\
\supprowhead{Shared structure}{sharedsub!55}
Template Cons.\,$\uparrow$ & Spearman correlation between each shot's mean-normalised vector of pairwise keyframe distances and the mean vector of the other shots. \\
Story Sep.\,$\uparrow$ & $1-\sum_{k,t}\lVert R_{k,t}-S_t\rVert^2/\sum_{k,t}\lVert R_{k,t}\rVert^2$, with shot-centred full-frame states $R_{k,t}$ and $S_t=K^{-1}\sum_kR_{k,t}$: within-shot change explained by one story-level stage pattern. \\
\supprowhead{Manifold coherence}{manifoldsub!55}
Grass.\ Align.\,$\uparrow$ & Mean $\lVert U_i^\top U_j\rVert_F^2/2$ between the top-2 subspaces $U_k$ of shots' centred character trajectories, minus the same towards a text-selected hard-negative story. \\
Manifold AUC\,$\uparrow$ & Mean of that margin, $G(h)$, over shot separations $h=1,\ldots,K-1$. \\
Proc.\ Align.\,$\uparrow$ & Mean, over shot pairs, of $1-\lVert X_iQ-X_j\rVert_F^2/2$ after optimal orthogonal alignment $Q$ of normalised rank-3 PCA trajectories. \\
Basis Cov.\,$\uparrow$ & Mean share $\lVert R_kVV^\top\rVert_F^2/\lVert R_k\rVert_F^2$ of each shot's residual captured by a shared rank-3 PCA basis $V$. \\
\supprowhead{Transport geometry}{transportsub!55}
Geo.\ Gap\,$\uparrow$ & $\mathbb{E}[r_{\mathrm{null}}]-\mathbb{E}[r_{\mathrm{true}}]$, with $r$ the normalised residual of a middle shot's projected quantiles from the segment joining its neighbours' distributions; the null uses false endpoint pairs. \\
TC-MRR, TC-R@1\,$\uparrow$ & Mean reciprocal rank and recall@1 of the true middle shot $P_k$ among all shots, ranked by the same residual given $P_{k-1}$ and $P_{k+1}$. \\
W-Path Str.\,$\uparrow$ & $W_2(P_1,P_K)/\sum_{k}W_2(P_k,P_{k+1})$ with exact $W_2$: how direct the story is in distribution space. \\
W-Turn\,$\downarrow$ & Mean angle between consecutive sliced-OT velocities $v_k$ of $P_k\!\rightarrow\!P_{k+1}$. \\
W-Accel.\,$\downarrow$ & Mean $\lVert v_k-v_{k-1}\rVert/\big(\tfrac12(\lVert v_k\rVert+\lVert v_{k-1}\rVert)\big)$. \\
Bridge Perc.\,$\uparrow$ & Percentile of a true middle shot's residual among those of false endpoint pairs (ties count half; $0.5$ is chance). \\
\bottomrule
\end{tabular}
\vspace{-0.8em}
\end{table}

\paragraph{Do different shots remain one story?}
Correct ordering alone does not make one story: independently generated shots can be well ordered yet occupy disconnected regions of representation space. Our largest and most consistent gains are in shared structure and manifold coherence, where ours wins on all six metrics and all three subsets; Template Cons., for example, rises from $0.05$--$0.20$ to $0.44$--$0.48$. Global coupling points the same way, with one exception (Shot-$\eta^2$ on AnimeShooter), so shots are less partitioned into isolated islands. Transport geometry is more dataset dependent: on Self-Collected, DrawVideo is ahead on six of its seven metrics, all by small margins. A plausible reading is that its per-shot sketches, traced from the source footage, directly supply the shot-to-shot layout that these path metrics reward, whereas we keep a common story manifold without forcing every narrative onto one geometric path.

\begin{table}[t]
\centering
\caption{\textbf{Scene and identity control.} Does the drawn character survive every scene change, and does the change land on the scene rather than on the character?}
\label{tab:supp_def_scene}
\vspace{-0.6em}
\scriptsize
\setlength{\tabcolsep}{2.5pt}
\renewcommand{\arraystretch}{1.13}
\begin{tabular}{@{}>{\raggedright\arraybackslash}p{0.255\columnwidth}>{\raggedright\arraybackslash}p{0.72\columnwidth}@{}}
\suppdefhead
\supprowhead{Scene responsiveness}{scenerespsub!55}
Scene Sel.\,$\uparrow$ & Background response to a scene cut in the row-normalised $3\times3$ matrix of \{identity change, scene cut, within-shot motion\} $\times$ \{identity, background, silhouette\} channels. \\
\supprowhead{Identity persistence}{identitysub!55}
ID-Horizon\,$\uparrow$ & Mean $s_k=c^\top z^{\mathrm{id}}(I_k^0)$ of later anchors to the shot-1 identity $c=z^{\mathrm{id}}(I_1^0)$. \\
Late-ID\,$\uparrow$ & The same mean over the last third of the shots. \\
ID-Rank\,$\uparrow$ & Reciprocal rank of the correct story when later identity states are retrieved among the shot-1 identities of all stories, averaged within shots, then over the horizon. \\
ID Half-Life\,$\uparrow$ & First horizon at which the retention $(s_h-s_{\mathrm{imp}})/(1-s_{\mathrm{imp}})$ drops to $0.5$, with $s_{\mathrm{imp}}$ the most similar wrong story; interpolated and right-censored. \\
\supprowhead{Selective scene reset}{resetsub!55}
Reset Sel.\,$\uparrow$ & Mean $\Delta^{\mathrm{bg}}/(\Delta^{\mathrm{bg}}+\Delta^{\mathrm{id}})$ at scene cuts. \\
Sel.\ Reset\,$\uparrow$ & Fraction of cuts with $\Delta^{\mathrm{bg}}>\tau_{\mathrm{bg}}$ and $\Delta^{\mathrm{id}}\leq\tau_{\mathrm{id}}$, both thresholds the pooled 95th percentiles of within-shot variation. \\
Sel.\ Change\,$\uparrow$ & Median over cuts of mean background over mean actor-region grayscale change, split by the union actor mask; above one means background-dominated change. \\
Shift-ID\,$\uparrow$ & Identity margin $z^\top c_{\mathrm{correct}}-\max_{u\neq\mathrm{correct}}z^\top c_u$ after the $25\%$ of cuts with the largest background shift, ranked by a criterion shared by both methods. \\
CP Surprise\,$\uparrow$ & Mean $F_{\mathrm{bg}}(\Delta^{\mathrm{bg}})-F_{\mathrm{id}}(\Delta^{\mathrm{id}})$, with $F$ the pooled within-shot distributions. \\
Reset Ang.\,$\downarrow$ & Mean angle ($^\circ$) of $(\Delta^{\mathrm{id}},\Delta^{\mathrm{bg}})$ from the background axis. \\
\bottomrule
\end{tabular}
\vspace{-0.8em}
\end{table}

\paragraph{Can identity persist without freezing the scene?}
High identity persistence could be obtained by copying the character together with its surroundings, and strong scene change could be obtained by losing the character. The scene and identity block therefore measures both at once. Ours keeps later shots closer to the drawn character on every identity metric and every subset, while the scene-cut metrics show that the change is concentrated in the background, not in the identity channel. On AI-Generated, for example, the identity half-life triples ($2.28$ \vs $0.76$) while selective reset success rises from $0.035$ to $0.201$; on Self-Collected, Sel.\ Reset is level ($0.462$ \vs $0.463$). Persistence thus comes with, not instead of, scene change, which is the behaviour SCA is designed for: selective re-anchoring rather than reference copying.

\ifsuppawidiag
\begin{figure*}[t]
\centering
\includegraphics[width=\textwidth]{figures/v2/supp_awi_diagnostics.pdf}
\vspace{-0.5em}
\caption{\textbf{A closer look at the waypoints.} (a) Where each waypoint lands: how far along its endpoint chord ($\alpha$) and how far off it ($\beta$). (b) The two new gaps against the original one; a point below $1$ on both axes means that both halves are easier than the jump they replace. (c) How much the harder gap shrinks, against how hard the jump was to begin with; this view is descriptive, since $d_C(A,B)$ appears on both axes.}
\label{fig:supp_awi_diag}
\vspace{-0.6em}
\end{figure*}
\fi

\begin{table}[t]
\centering
\caption{\textbf{Spatial and motion control, and supervision efficiency.} Is the motion the character's own, and what does each user sketch buy?}
\label{tab:supp_def_motion}
\vspace{-0.6em}
\scriptsize
\setlength{\tabcolsep}{2.5pt}
\renewcommand{\arraystretch}{1.13}
\begin{tabular}{@{}>{\raggedright\arraybackslash}p{0.255\columnwidth}>{\raggedright\arraybackslash}p{0.72\columnwidth}@{}}
\suppdefhead
\supprowhead{Spatial and motion control}{motionhead}
Motion Own.\,$\uparrow$ & $M_{\mathrm{actor}}/(M_{\mathrm{actor}}+M_{\mathrm{bg}})$ on static-camera beats; actor motion from foreground centroid and silhouette change, background motion from a robust affine fit (ORB with RANSAC, phase correlation as fallback). \\
Motion Loc.\,$\uparrow$ & Percentile of the actor's share of grayscale change, $O(M)=\sum CM/\sum C$, among 200 random translations of the same mask $M$ ($0.5$ is chance). \\
Actor Enrich.\,$\uparrow$ & $O(M)/A$ on static-camera beats with visible body motion, $A$ the actor's area fraction ($1$ is change proportional to area). \\
\supprowhead{Supervision efficiency}{effhead}
Sketch Comp.\,$\uparrow$ & $K/B$ shots per user sketch; fixed by the protocol ($B=1$ for ours, $B=K$ for DrawVideo). \\
Sem.\ Yield\,$\uparrow$ & $\sum_iq_i/B$, with $q_i\in[0,1]$ the VLM validity (rated $0$--$4$) of each anchor and keyframe for its intended state. \\
QAC\,$\uparrow$ & $(K/B)\,\bar q$, with $\bar q$ the mean validity. Sem.\ Yield and QAC are computed with Qwen3-VL and InternVL separately. \\
\bottomrule
\end{tabular}
\vspace{-0.8em}
\end{table}

\paragraph{Does motion belong to the character?}
The motion metrics separate actor motion from global image or camera change. Ours has higher motion ownership and localisation on every subset, so the visible progression is concentrated around the subject. Actor enrichment agrees on AnimeShooter and Self-Collected and favours DrawVideo on AI-Generated ($1.57$ \vs $1.68$). Together with the temporal block, this shows that the sequence is not only ordered, but that the change producing the order is located on the actor. ControlSketch-Story shows the same behaviour (Motion Own.\ $0.865$) under native single-sketch conditioning.

\paragraph{What does each user sketch buy?}
DrawVideo uses one sketch per shot and ours one per story, a $9.71$--$10.05\times$ sketch compression. Compression alone would be meaningless if the panels failed their intended states, so Semantic Yield and QAC fold in the VLM validity of every panel. Since QAC $=(K/B)\,\bar q$, the per-panel validity itself is $\bar q\approx\text{QAC}\cdot B/K$. Under Qwen3-VL it is $0.75$ \vs $0.85$ (AI-Gen), $0.82$ \vs $0.71$ (AnimeS) and $0.87$ \vs $0.76$ (Self-C) for ours \vs DrawVideo, and under InternVL $0.78$ \vs $0.80$, $0.79$ \vs $0.78$ and $0.79$ \vs $0.80$. Our per-panel validity is thus higher on two of three subsets under Qwen3-VL and within about $0.02$ under InternVL, and never more than $0.1$ below the per-shot baseline. The roughly tenfold gain in content per sketch therefore comes from the sketch budget, not from a collapse in validity.

\paragraph{Overall.}
Read together, \cref{tab:main_comparison,tab:compact_storyboard_eval,tab:supp_full} support the three scales of the framework. Standard quality and control hold up. Cross-shot identity with selective scene change supports SCA. Ordered within-shot progression with actor-localised change supports CPI. The event-completion and dynamic-control gains are consistent with the extra temporal support of AWI, whose mechanism is isolated in \cref{sec:supp_awi_analysis}.

\section{AWI Analysis}
\label{sec:supp_awi_analysis}

This section details \cref{fig:quant_awi}. It does not re-evaluate the trigger. It asks what the inserted waypoint achieves once a gap has been selected. For every fired pair, $A$ is the start keyframe, $B$ the end keyframe and $M$ the waypoint. Here $M$ is the Balanced-mode waypoint for every fired pair, since its objective is exactly to shrink the harder of the two resulting gaps, which is what \cref{fig:quant_awi} measures. The adaptive selector is compared with both modes in \cref{tab:hyperparameter_sensitivity}.

\paragraph{Representations.}
AWI triggers on the cosine separation $\rho$ (\cref{sec:awi}) and selects with cosine distances (\cref{eq:supp_awi_metric}); the analysis uses Euclidean distances between normalised embeddings,
\begin{equation}
d_R(X,Y)=\big\lVert\hat\phi_R(X)-\hat\phi_R(Y)\big\rVert_2,
\qquad R\in\{D,C\},
\label{eq:supp_awi_eval_dist}
\end{equation}
where $\hat\phi_R=\phi_R/\lVert\phi_R\rVert_2$ for the DINOv2 ($D$) and CLIP ($C$) encoders $\phi_R$. Since $d_D^2(A,B)=2\rho_{ab}$, $d_D$ orders endpoint pairs exactly as the trigger does; it is used here only as an analysis metric. Both panels of \cref{fig:quant_awi} use CLIP, a representation that AWI's trigger does not use.

\paragraph{Dataset-balanced pooling.}
The datasets contribute different numbers of AWI events. So that the largest dataset does not dominate, every dataset receives equal total mass, $P_{\mathrm{combined}}=\tfrac1D\sum_{d=1}^{D}P_d$, shared equally among its events. All densities, medians, percentiles and quantile reductions below use these weights.

\paragraph{The harder gap shrinks (\cref{fig:quant_awi}a).}
Without AWI, the transition to be rendered is $G_C^{\mathrm{orig}}=d_C(A,B)$; with AWI, the harder of the two remaining transitions is $G_C^{\mathrm{AWI}}=\max\big[d_C(A,M),d_C(M,B)\big]$. The panel shows the two balanced distributions, and the connecting lines join matched population quantiles, not individual pairs. For quantile $q$, the relative reduction is
\begin{equation}
\mathcal{R}_q=1-\frac{Q_q(G_C^{\mathrm{AWI}})}{Q_q(G_C^{\mathrm{orig}})},
\label{eq:supp_awi_quantile}
\end{equation}
which is $9.7\%$, $10.5\%$, $10.1\%$, $10.0\%$ and $10.7\%$ at $Q_{25}$, $Q_{50}$, $Q_{75}$, $Q_{90}$ and $Q_{95}$. The reduction is as large in the hard $Q_{95}$ tail as at the median, so it is not confined to a few extreme transitions.

\paragraph{The waypoint belongs to its pair (\cref{fig:quant_awi}b).}
We next ask whether the same geometry could be reproduced by a plausible but wrong intermediate frame. With $a,m,b$ the normalised CLIP embeddings of $A,M,B$, the closest point of the finite segment $[a,b]$ to $m$ is $p^\star=a+\lambda^\star(b-a)$ with $\lambda^\star=\operatorname{clip}_{[0,1]}\big(\langle m-a,b-a\rangle/\lVert b-a\rVert_2^2\big)$, and the normalised segment deviation is
\begin{equation}
S_C=\frac{\lVert m-p^\star\rVert_2}{d_C(A,B)} .
\label{eq:supp_awi_segdev}
\end{equation}
For the true condition, every waypoint is scored against its own endpoints $(A_i,M_i,B_i)$. For the hard-shuffled null, $(A_i,B_i)$ are kept and $M_i$ is replaced by another transition's waypoint $M_j$, drawn as a plausible negative from a hierarchical null pool that excludes the true one. The two ridgelines share the horizontal axis $S_C$; their vertical offset only separates them. The median deviation of the shuffled waypoint is $1.39\times$ that of the true one, $\hat S_{R}/\hat S_{\mathrm{AWI}}=1.39$, so the selected frames lie on their own pair's path rather than being generic in-between-looking frames.

\ifsuppawidiag
\paragraph{Additional diagnostics (\cref{fig:supp_awi_diag}).}
Three further views use the same events. \emph{(a) Waypoint position.} In DINOv2 space, with $a,m,b$ now the DINO embeddings, the waypoint's chord progress and normalised residual are
\begin{equation}
\alpha=\frac{\langle m-a,b-a\rangle}{\lVert b-a\rVert_2^2},
\qquad
\beta=\frac{\lVert(m-a)-\alpha(b-a)\rVert_2}{\lVert b-a\rVert_2},
\label{eq:supp_awi_alpha_beta}
\end{equation}
the normalised counterparts of $\pi(t)$ and $\delta(t)$. $\alpha=0$ and $\alpha=1$ are the endpoints, $0<\alpha<1$ means the waypoint projects between them, and $\beta$ measures how far it leaves the straight chord. Since $\beta\geq0$, the lower half of the panel only mirrors the upper half. \emph{(b) Sub-gap phase portrait.} With $r_A=d_D(A,M)/d_D(A,B)$ and $r_B=d_D(M,B)/d_D(A,B)$, the point $(1,1)$ is the original gap on both sides, and $r_A<1$, $r_B<1$ means both new transitions are easier than the original; $\max(r_A,r_B)<1$ means even the harder one is. The marker $(0.5,0.5)$ is the straight equal split, given for reference; AWI does not aim for it. Unlike a scalar split ratio, the portrait shows whether the reduction happens on both sides of the waypoint or only on one. \emph{(c) Gain against difficulty.} Each event is plotted at $\big(d_C(A,B),\Delta_C\big)$ with $\Delta_C=d_C(A,B)-\max[d_C(A,M),d_C(M,B)]$, so $\Delta_C>0$ is a reduction of the hardest gap. Events are grouped into dataset-balanced equal-mass bins along $d_C(A,B)$, and the curve and band give the weighted median and 10th--90th percentiles of $\Delta_C$ in each bin. Because $d_C(A,B)$ appears on both axes, the rising trend is descriptive and is not, by itself, evidence that AWI adapts causally to difficulty.
\fi

\paragraph{Scope.}
This analysis evaluates AWI at the keyframe level: whether the waypoint shrinks the hardest gap, and whether it is specific to its transition. It does not measure the rendered video. That is done by the equal-length comparison with Direct~2F in \cref{tab:awi_vs_direct}, the user study (\cref{tab:user_study}) and the examples of \cref{fig:awi_qual}.

\section{User Study}
\label{sec:supp_user}
\renewcommand{\dbltopfraction}{0.95}\setcounter{dbltopnumber}{2}\renewcommand{\textfraction}{0.05}

\begin{figure*}[t]
\centering
\includegraphics[width=\textwidth]{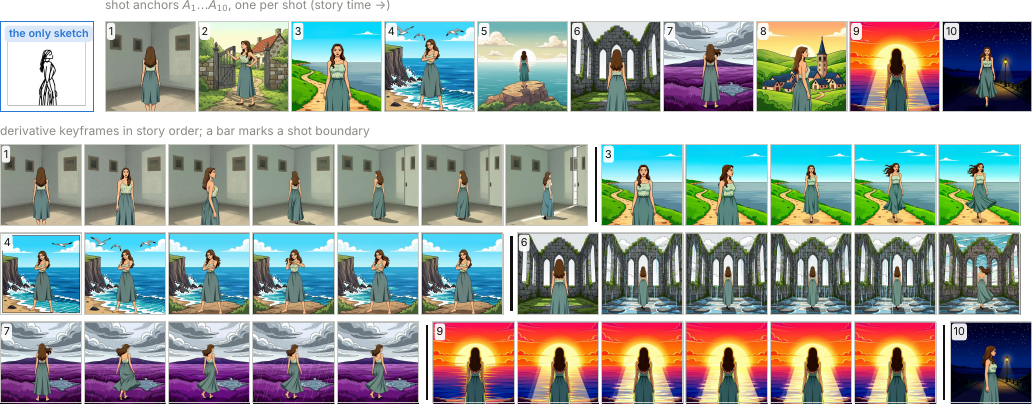}
\vspace{-1.6em}
\caption{\textbf{One drawing, one whole storyboard.} This is the full storyboard behind \cref{fig:qual2}. From the emptied room at dawn to the coastal road at night, the ten anchors (top) carry one woman through new places, light and weather, yet her dress and hair stay her own. Below, the derivative keyframes of shots 1, 3, 4, 6, 7, 9 and 10 carry each action forward, with bars marking the shot boundaries.}
\label{fig:qual_supp_girl}
\vspace{-0.8em}
\end{figure*}

\begin{figure*}[t]
\centering
\includegraphics[width=\textwidth]{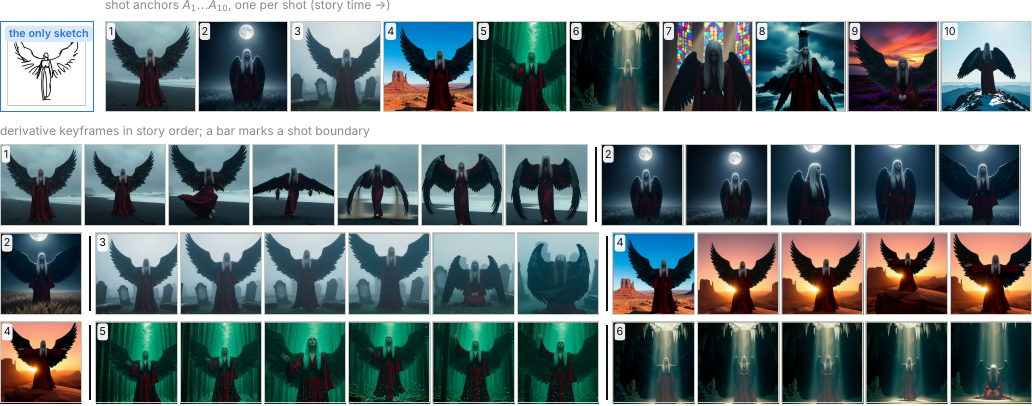}
\vspace{-1.6em}
\caption{\textbf{Wings across ten worlds.} The winged character of \cref{fig:cpi} travels from fog and moonlight to a red desert, a green-lit forest, a stained-glass hall, a stormy coast and a snowy summit, and the ten anchors (top) keep the same wings, robe and silhouette throughout. Below, the derivative keyframes of shots 1--6 show each action unfolding within its shot, with bars marking the shot boundaries.}
\label{fig:qual_supp_darkangel}
\vspace{-0.8em}
\end{figure*}

\begin{table}[t]
\centering
\caption{\textbf{What participants were asked.} The question shown for each criterion of \cref{tab:user_study}. Above AWI, all three videos were rated from 1 (very poor) to 5 (excellent) before the preferred one was chosen; the AWI rows are forced choices between two videos.}
\label{tab:supp_user_criteria}
\vspace{-0.6em}
\scriptsize
\setlength{\tabcolsep}{2.5pt}
\renewcommand{\arraystretch}{1.0}
\begin{tabular}{@{}>{\raggedright\arraybackslash}p{0.17\columnwidth}>{\raggedright\arraybackslash}p{0.81\columnwidth}@{}}
\toprule
\textbf{Criterion} & \textbf{Question} \\
\midrule
\multicolumn{2}{@{}l}{\textit{Within-shot}} \\
Character & How well does each video preserve the whole character identity (face, hairstyle, clothing/outfit, body proportions, distinctive details, and important props) while the scene unfolds? \\
Action & How clearly does each video perform the intended actions or events within the scenes? \\
Progression & How well does the movement develop from one action state to the next rather than remaining static, repeating, or jumping abruptly? \\
Naturalness & How natural and smooth does the character's movement look within the scenes? \\
Stability & How visually stable is each video, without unintended flickering, distortions, disappearing details, or sudden changes to the character, clothing, colors, or background? \\
\midrule
\multicolumn{2}{@{}l}{\textit{Cross-shot}} \\
Identity & How well does each video preserve the same whole character across the transition (including face, hairstyle, clothing/outfit, body proportions, distinctive details, accessories, and important props)? \\
Next-shot & How well does each video realize the intended next scene or story segment, whether through a changed environment/viewpoint or a clear continuation of the action? \\
Preservation & How well does each video make the intended scene/story changes while keeping the character's complete visual identity consistent across appearance? \\
Narrative & How well does the new scene feel like a coherent continuation of the same story? \\
\midrule
\multicolumn{2}{@{}l}{\textit{Two-scene}} \\
Coherence & How coherent and easy to follow is the complete multi-scene story? \\
Quality & Considering whole-character consistency, clothing/appearance stability, motion, intended actions, story transitions, and story progression together, how would you rate the overall quality of each video? \\
\midrule
\multicolumn{2}{@{}l}{\textit{AWI}} \\
Overall & Which video handles the transition better overall? \\
Progression & Which video lets the intended change develop more completely and naturally? \\
Weaker\,$\downarrow$ & Not asked separately: the video not chosen for Overall. \\
\bottomrule
\end{tabular}
\vspace{-0.8em}
\end{table}

Eighteen participants took part in a blind, randomised study (\cref{tab:user_study}) on two two-scene stories. Every comparison shows three videos side by side, from ours, DrawVideo~\cite{xu2026drawvideo} and VACE~\cite{jiang2025vace}, labelled only as Video A, Video B and Video C. Each story is judged in four stages (scene 1, scene 2, the scene change and the whole story), and the letters are reassigned at every stage. A reference panel keeps the intended appearance and story visible throughout, so participants judge against the intended content rather than guessing it. Participants are also told that character identity means the whole visual person, \ie face, hairstyle, clothing, body proportions, distinctive accessories and important props, whereas pose, expression and action may change. For each criterion of \cref{tab:supp_user_criteria}, they rate all three videos from 1 to 5 and then choose the video they prefer for that aspect. Within-shot questions are judged on a single scene, cross-shot questions on the scene change, and two-scene questions on the complete video. Pref.\ in \cref{tab:user_study} reports how often ours was the preferred video, a separate judgement and not derived from the mean ratings.

In a short second part, participants compared AWI with Direct~2F on four transitions. The two clips of a pair share the same endpoint keyframes and the same length, and they are shown blind and in random A/B order. Participants chose which video handled the transition better overall and which let the intended change develop more completely and naturally, and then ticked the problems they had noticed in the weaker one, such as a movement that did not fully happen, a sudden jump or a stall. The Weaker row of \cref{tab:user_study} is therefore the complement of the Overall choice.

\section{Complete Stories}
\label{sec:supp_qual}

The main paper shows only a few keyframes per shot. \cref{fig:qual_supp_girl,fig:qual_supp_darkangel} open up two stories before any video is rendered: the single sketch, all ten anchors $A_1,\ldots,A_{10}$ and the derivative keyframes of the shots listed in each caption. \cref{fig:qual_supp_girl} is the story of \cref{fig:qual2}; \cref{fig:qual_supp_darkangel} follows the winged character of \cref{fig:cpi}.